\PassOptionsToPackage{table}{xcolor}
\documentclass[10pt,twocolumn,letterpaper]{article}

\usepackage[textwidth=6.875in,textheight=8.875in,top=1in,hcentering,columnsep=0.3125in]{geometry}
\usepackage{times}
\usepackage{amsmath,amssymb}
\usepackage{xcolor,graphicx}
\usepackage{booktabs,multirow}
\usepackage[font=small,labelsep=period]{caption}
\usepackage{enumitem,needspace,pifont}
\usepackage{tcolorbox}
\tcbuselibrary{skins}
\usepackage[numbers,sort&compress]{natbib}
\usepackage[hyphens]{url}
\usepackage{hyperref}

\definecolor{linkblue}{rgb}{0.21,0.49,0.74}
\definecolor{oursblue}{RGB}{235,243,250}
\definecolor{bfgray}{RGB}{242,242,242}
\setlist[itemize]{noitemsep,leftmargin=*,topsep=0pt}
\makeatletter
\newcommand{\includegraphicwithgroup}[2][]{%
  \begingroup
  \ifdefined\Gread@transgroupfalse
    \let\Gread@transgrouptrue\Gread@transgroupfalse
  \fi
  \includegraphics[#1]{#2}%
  \endgroup
}
\renewcommand{\@maketitle}{%
  \newpage\null\vskip 6pt
  \begin{center}
    {\Large\bfseries \@title\par}
    \ifx\@author\@empty\else
      \vskip 12pt
      {\large\begin{tabular}[t]{c}\@author\end{tabular}\par}
    \fi
  \end{center}
  \vskip 12pt
}
\renewcommand{\@seccntformat}[1]{\csname the#1\endcsname.\enspace}
\renewcommand{\section}{\@startsection{section}{1}{\z@}%
  {-10pt plus -2pt minus -2pt}{7pt}{\normalfont\large\bfseries}}
\renewcommand{\subsection}{\@startsection{subsection}{2}{\z@}%
  {-8pt plus -2pt minus -2pt}{5pt}{\normalfont\normalsize\bfseries}}
\makeatother
\renewenvironment{abstract}{%
  \par\begin{center}\large\bfseries Abstract\end{center}
  \noindent\itshape\ignorespaces
}{\par\vspace{10pt}}

\newcommand{\PaperTitle}{Who Should Share a Scale? Correction-Aware Token Regrouping for Multimodal KV Cache Quantization}
\title{\PaperTitle}
\date{}
\author{%
  Yangchengyu Zhou\textsuperscript{1,*}\quad
  Yuhang Zhou\textsuperscript{1,*}\quad
  Lisha Ji\textsuperscript{1,*}\quad
  Zhiping Wu\textsuperscript{2}\quad
  Wenbin Li\textsuperscript{1,\textdagger}\\[3pt]
  {\normalsize\shortstack[c]{%
    \textsuperscript{1}\,School of Intelligence Science and Technology, Nanjing University\\
    \textsuperscript{2}\,School of Electronic Science and Engineering, Nanjing University
  }}%
}
\newcommand{\PaperAuthorNames}{Yangchengyu Zhou, Yuhang Zhou, Lisha Ji, Zhiping Wu, Wenbin Li}
\newcommand{\PaperAuthorNote}{%
  \begingroup
  \renewcommand{\thefootnote}{\fnsymbol{footnote}}%
  \footnotetext[1]{Equal contribution.}%
  \footnotetext[2]{Corresponding author: \href{mailto:liwenbin@nju.edu.cn}{\textcolor{black}{\nolinkurl{liwenbin@nju.edu.cn}}}.}%
  \endgroup
}

\hypersetup{colorlinks=true,allcolors=linkblue,pdftitle={\PaperTitle},pdfauthor={\PaperAuthorNames},pdfdisplaydoctitle=true}

\begin{document}
\maketitle
\PaperAuthorNote
\begin{abstract}
Deploying vision-language models (VLMs) on memory-constrained GPUs motivates extremely low-bit KV cache quantization.
In block-wise quantization of cached keys, the tokens in a block share a scale, so a single token can enlarge the quantization step size of the entire block, and the same key is reconstructed more or less accurately depending on which tokens share its block.
This raises a central question: who should share a scale?
Grouping by sequence position or key similarity does not account for the attention bias correction applied after quantization.
Since regrouping changes the shared scales, it affects both key reconstruction and this correction, so lower key reconstruction error does not necessarily imply lower attention-output error after correction.
We therefore propose Correction-Aware Token Regrouping (CATR), which optimizes scale sharing through token exchanges between blocks, guided by their estimated effect on the attention-layer output error after Jensen correction.
CATR requires no training or calibration data and leaves the quantization bitwidth and KV cache storage unchanged.
On five multimodal benchmarks with Qwen3-VL-2B, Qwen3-VL-4B, and InternVL3.5-4B, CATR attains the lowest effective KV bitwidth among the compared methods, using 14.0--24.9\% fewer bits with comparable or higher average accuracy.
Under a matched 2-bit configuration, it achieves the highest average accuracy on all three models.
\end{abstract}

\section{Introduction}
\label{sec:intro}

\begin{figure}[t]
  \centering
  \includegraphics[width=0.95\linewidth]{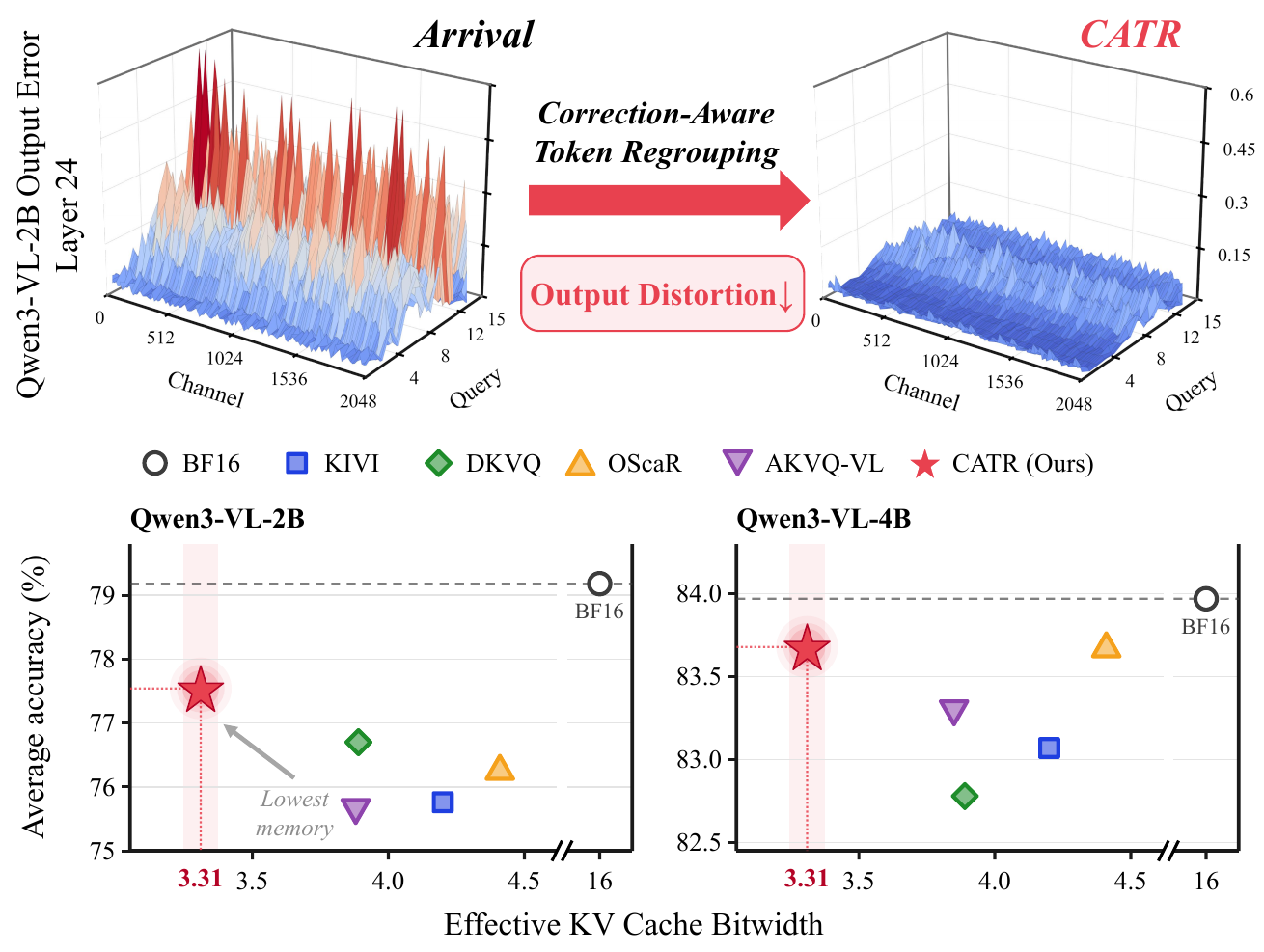}
  \caption{\textbf{Top:} post-correction output error $|\hat{o}-o|/\mathrm{RMS}(o)$ of arrival-order blocks vs.\ CATR on Qwen3-VL-2B at layer~24, using the same tokens, 2-bit budget, and Jensen correction.
  \textbf{Bottom:} average accuracy over five benchmarks vs.\ effective KV bitwidth.}
  \label{fig:teaser}
\end{figure}

Vision-language models (VLMs) keep long sequences of visual and textual tokens in the KV cache, which makes the cache a dominant source of inference memory.
Extremely low-bit KV cache quantization reduces this cost~\cite{liu2024kivi,hooper2024kvquant}, but at 2 bits, accuracy hinges on which tokens share a scale.
In block-wise per-channel key quantization, all tokens in a block share one quantization step size per channel, so a single token that widens a channel's range coarsens the reconstruction of every other token in the block.
At a fixed bitwidth, the same cached key can therefore be reconstructed more or less accurately depending only on which tokens share its block.
This raises a central question: \emph{who should share a scale?}

Existing quantizers improve quantization statistics or granularity rather than directly optimizing token membership.
KIVI~\cite{liu2024kivi} quantizes keys per channel within sequential token blocks, DKVQ~\cite{fan2026dkvq} adapts block granularity to local outliers, SKVQ~\cite{duanmu2024skvq} reorders channels, and OScaR~\cite{su2026oscar} combines rotation with token scaling.
In all of them, the tokens sharing a scale are still determined by sequence position.
Clustering-based methods explicitly reassign tokens, but pursue different objectives.
QVG~\cite{xi2026qvg} groups video tokens with k-means, and QuantWM~\cite{zhao2026quantwm} selects centroids by query sensitivity and residual error.
However, both assign tokens to stored centroids for residual coding in video generation, rather than deciding which tokens share a scale in fixed-capacity blocks.
Neither evaluates an assignment by its effect on the attention-layer output after correction: QVG relies on key similarity alone, and QuantWM compensates only after the assignment is fixed.

Modality-aware methods treat visual and textual tokens differently, but they also keep membership fixed.
AKVQ-VL~\cite{su2025akvqvl} changes per-token precision, CalibQuant~\cite{han2025calibquant} calibrates attention over a fixed visual sharing set, and WindowQuant~\cite{tao2026windowquant} and OmniKVQuant~\cite{yoo2026omnikvquant} form groups from visual windows or consecutive tokens.
These methods indicate that visual and textual tokens should not be quantized alike.
Block-wise quantization can accommodate this difference by routing visual and textual keys to separate pools of fixed-capacity blocks, so that the two modalities never share a scale.
However, the tokens of a modality-pure block can still differ markedly in their channel-wise distributions, and arrival order leaves their membership unoptimized.

A natural criterion for choosing block membership is key reconstruction error, but it does not account for the attention bias correction applied after quantization.
The Jensen bias correction of Tuncer et~al.~\cite{tuncer2026jensen}, derived from quantization step sizes, counteracts the attention-weight inflation caused by key quantization.
Under shared per-channel scales, the correction is constant across tokens within a block for a given query: it compensates for shifts in attention mass across blocks, but cannot remove token-specific logit errors within a block.
Since regrouping changes the shared scales, it alters both the key reconstruction error and how much of that error the correction removes.
Consequently, a grouping with lower key reconstruction error does not necessarily yield lower attention-output error after correction.

As illustrated in Fig.~\ref{fig:teaser} (top), arrival-order blocks still leave pronounced spikes in the attention-output error even after Jensen correction.
Our key insight is therefore to optimize token membership by the attention-layer output after correction, rather than key reconstruction error alone.
Based on this insight, we propose Correction-Aware Token Regrouping (CATR), which suppresses these spikes with the same tokens and 2-bit budget.
CATR formulates this as a correction-aware optimization problem over fixed-capacity blocks, whose objective is the output error measured after the output projection $\mathbf W_O$ and thus captures the joint effects of key reconstruction and the correction.
To solve this problem, CATR uses prefill queries to guide bounded token exchanges among fixed-capacity blocks within separate visual and textual pools.
Each candidate placement is scored by a first-order surrogate of this error that accounts for changes in the reconstruction and correction of both the moved token and the existing members of its destination block, and a capacity-constrained assignment then updates block membership.
CATR preserves the token count, block capacity, 2-bit encoding, and KV cache storage budget of the arrival-order baseline, and requires neither model training nor offline calibration data.
As shown in Fig.~\ref{fig:teaser} (bottom), CATR achieves a better accuracy--bitwidth trade-off than existing methods across five multimodal benchmarks: on Qwen3-VL-2B, it improves the average accuracy over the strongest baseline by 0.94\% with 14.9\% fewer effective KV bits, and on Qwen3-VL-4B, it matches the strongest baseline with 24.9\% fewer bits.

Our contributions are threefold:
\begin{itemize}
\item We formulate token membership in fixed-capacity KV quantization blocks as a correction-aware optimization problem, capturing the joint effects of key reconstruction and Jensen bias correction on attention-layer outputs.
\item We propose CATR, which uses prefill queries to guide token exchanges between fixed-capacity blocks, accounting for changes in the reconstruction and correction of both moved tokens and the other members of their new blocks while preserving the 2-bit KV cache budget.
\item CATR achieves strong performance across five multimodal benchmarks, particularly under 2-bit KV quantization, where it outperforms existing methods in average accuracy while requiring fewer effective KV bits.
\end{itemize}

\section{Related Work}
\label{sec:related_work}

\noindent\textbf{KV Cache Quantization.}
KIVI~\cite{liu2024kivi} adopts per-channel key and per-token value quantization, while KVQuant~\cite{hooper2024kvquant} combines pre-RoPE key quantization with non-uniform quantization and outlier isolation.
SKVQ~\cite{duanmu2024skvq} reorders channels and applies group-wise clipped dynamic quantization.
CQ~\cite{zhang2024cq} couples multiple channels through learned codebooks, and TurboQuant~\cite{zandieh2025turboquant} combines random rotation with near-optimal scalar quantization.
DKVQ~\cite{fan2026dkvq} adapts block granularity to local outliers, OTT~\cite{su2025ott} keeps outlier tokens in full precision, and OScaR~\cite{su2026oscar} combines channel rotation~\cite{ashkboos2024quarot,su2025rotatekv} with token scaling to reduce token-norm imbalance.
For VLMs, AKVQ-VL~\cite{su2025akvqvl} allocates precision by attention saliency, CalibQuant~\cite{han2025calibquant} calibrates low-bit visual attention, and VidKV~\cite{tao2025vidkv} combines mixed-precision keys with sub-2-bit values.
WindowQuant~\cite{tao2026windowquant} allocates window-wise precision, TriAxialKV~\cite{shen2026triaxialkv} uses temporal, modal, and semantic tags, and OmniKVQuant~\cite{yoo2026omnikvquant} uses local key ranges and modality-specific value rotations.
They improve the quantizer, its granularity, or its adaptation to modality, but do not directly optimize which tokens share the same scale within existing fixed-capacity blocks.

\noindent\textbf{Token Grouping and Attention Correction.}
PAROAttention~\cite{zhao2025paroattention} reorders spatiotemporal token layouts for block-wise sparse and quantized computation.
QVG~\cite{xi2026qvg} clusters video tokens by similarity and quantizes residuals to cluster centroids.
QuantWM~\cite{zhao2026quantwm} incorporates query sensitivity and residual statistics into centroid selection, and then applies low-rank attention compensation.
NanoKV~\cite{lu2026nanokv} compresses centroid residuals into low-bit latent codes and optimizes key decoders to preserve Transformer outputs.
Tuncer et~al.~\cite{tuncer2026jensen} derive a Jensen bias correction for attention-weight inflation caused by key quantization, while CompKV~\cite{huang2026compkv} selects blocks for exact sparse-attention reads by the error remaining after compensation.
CATR keeps the 2-bit key quantizer and value cache fixed, and optimizes membership in fixed-capacity blocks by the attention-layer output after Jensen correction.

\section{Preliminaries}
\label{sec:preliminaries}

\subsection{Modality-Separated Block Quantization}
\label{sec:kv-quantization}

We consider one query head of width $d$ in a fixed attention layer and omit its head index in this section.
Let $\mathbf q_t$ denote the query at position $t$, and $\mathbf k_i,\mathbf v_i$ the key and value at position $i$ from its associated KV head.
Visual and textual tokens are routed to separate pools, each partitioned into fixed-capacity key blocks $B$ of \mbox{$G=64$} tokens, while incomplete blocks remain in BF16.
We write $\Pi$ for the resulting key partition and $B_\Pi(i)$ for the block containing token $i$.
Keys and values are rotated by a normalized Walsh-Hadamard transform $\mathbf R$ and then quantized with asymmetric uniform quantization at \mbox{$b_q=2$} bits.
A set of values $\mathcal S$ that share one scale has step size
\begin{equation}
\Delta_{\mathcal S}=\frac{\max\mathcal S-\min\mathcal S}{2^{b_q}-1}.
\label{eq:prelim-step-size}
\end{equation}
Following KIVI~\cite{liu2024kivi}, each key block shares one scale per channel across its $G$ tokens, and each value token has its own scale over its $d$ channels, giving the sharing sets
\begin{equation}
\begin{aligned}
\mathcal S^K_{B,c}
&=\bigl\{[\mathbf R\mathbf k_j]_c : j\in B\bigr\},\\
\mathcal S^V_i
&=\bigl\{[\mathbf R\mathbf v_i]_c : c=1,\ldots,d\bigr\}.
\end{aligned}
\label{eq:prelim-sharing-sets}
\end{equation}
We denote by $\widehat{\mathbf k}_i(B)$ the key reconstructed in the original basis when token $i$ is quantized in block $B$, and by $\widehat{\mathbf v}_i$ the reconstructed value.
Values are packed in arrival order with fixed quantization grids, so only key-block membership changes, while the original token indices preserve key--value pairing and causal masking.

\subsection{Jensen-Corrected Attention}
\label{sec:jensen-prelim}

Let $s_{ti}$ and $\widehat{s}_{ti}(B)$ denote the original and quantized
logits, with perturbation $\delta_{ti}(B)=\widehat{s}_{ti}(B)-s_{ti}$:
\begin{equation}
s_{ti}=\frac{\mathbf q_t^{\top}\mathbf k_i}{\sqrt d},\qquad
\widehat{s}_{ti}(B)=\frac{\mathbf q_t^{\top}\widehat{\mathbf k}_i(B)}{\sqrt d}.
\label{eq:prelim-logit-perturbation}
\end{equation}
Under independent zero-mean uniform quantization errors across rotated key channels, Jensen's inequality gives \mbox{$\mathbb E[\exp(\delta)]\geq 1$}, so key quantization inflates the expected unnormalized attention weight.
Following Tuncer et~al.~\cite{tuncer2026jensen}, the second-order approximation \mbox{$\log\mathbb E[\exp(\delta)]\approx\operatorname{Var}(\delta)/2$} yields the Jensen offset $\beta_{t,B}$ and the corrected logit
\begin{equation}
\begin{aligned}
\beta_{t,B}
&=\frac{1}{24d}\sum_{c=1}^{d}
[\mathbf R\mathbf q_t]_c^{2}\,
\widetilde{\Delta}_{B,c}^{\,2},\\[2pt]
\widetilde{s}_{ti}(B)
&=\widehat{s}_{ti}(B)-\beta_{t,B},
\end{aligned}
\label{eq:catr-corrected-logits}
\end{equation}
where $\widetilde{\Delta}_{B,c}$ is the effective step size of $\mathcal S^K_{B,c}$, set to zero for exactly reconstructed constant channels.
For a given query, the offset is constant across all tokens in a block.

Quantized keys use the corrected logits $\widetilde{s}_{ti}(B_\Pi(i))$, while BF16 keys retain their original logits $s_{ti}$.
The attention weights $p_{ti}(\Pi)$ are the softmax of these logits over all causally visible positions in both pools, and are combined with the reconstructed values to compute the attention-layer output after the output projection $\mathbf W_O$.

\section{Method}
\label{sec:catr-method}

\begin{figure*}[!t]
  \centering
  \includegraphicwithgroup[width=\textwidth]{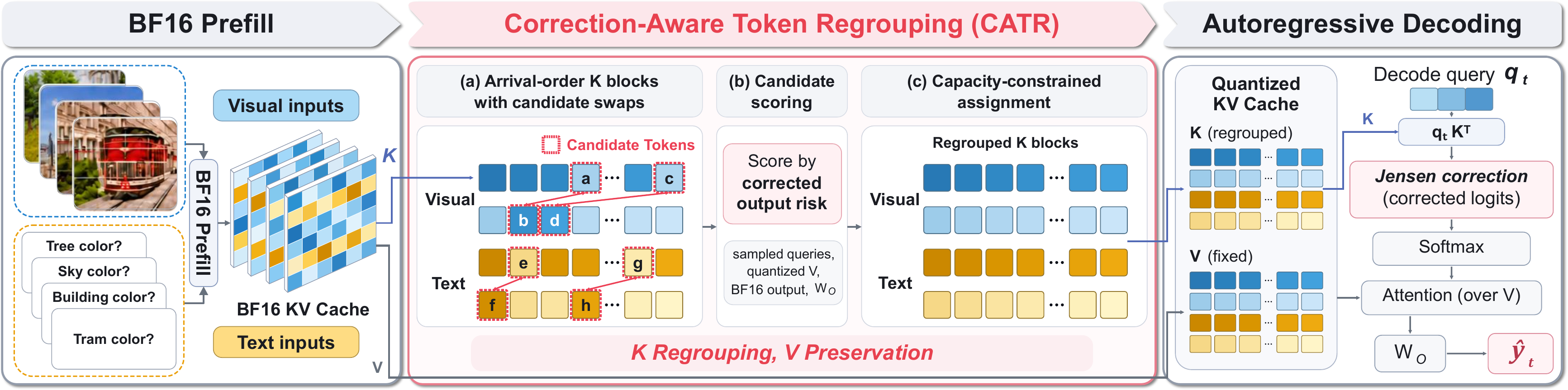}
  \caption{\textbf{CATR framework.} BF16 prefill provides queries and reference KV states.
  Within each modality pool, (a) arrival-order K blocks define candidate swaps,
  (b) candidate scoring estimates their effect on corrected outputs, and
  (c) capacity-constrained assignment produces regrouped K blocks.
  Autoregressive decoding uses the fixed V cache and Jensen-corrected attention.}
  \label{fig:catr-overview}
\end{figure*}

\subsection{Problem Formulation}
\label{sec:catr-formulation}

CATR optimizes scale sharing by changing key-block membership in the
modality-separated cache of Sec.~\ref{sec:kv-quantization}. It preserves the
quantizer, bitwidth, block capacities, values, and logical token positions.
We evaluate each layout by its attention-layer output distortion after
Jensen correction, so the search accounts for both key reconstruction and
the correction applied at decoding.

We restore the query-head index
$h\in\{1,\ldots,H\}$ as a superscript $(h)$.
Keys and values with this label come from the associated KV head.
Thus, query heads in the same GQA group share these keys and values.
For visible positions $\mathcal V_t$
and corrected attention weights $p_{ti}^{(h)}(\Pi)$, the head and projected
outputs under partition $\Pi$ are
\begin{equation}
\begin{aligned}
\mathbf o_t^{(h)}(\Pi)
  &=\sum_{i\in\mathcal V_t}p_{ti}^{(h)}(\Pi)\,\widehat{\mathbf v}_i^{(h)},\\[2pt]
\widehat{\mathbf y}_t(\Pi)
  &=\sum_h\mathbf W_O^{(h)}\mathbf o_t^{(h)}(\Pi)+\mathbf b_O .
\end{aligned}
\label{eq:catr-output}
\end{equation}
Here $\widehat{\mathbf v}_i^{(h)}$ is the value read from the cache,
$\mathbf W_O^{(h)}\in\mathbb R^{D\times d}$ contains the output-projection
columns for head $h$, and $\mathbf b_O$ is its bias (zero when absent).
We recompute the BF16 reference $\mathbf y_t^\star\in\mathbb R^D$ using
the original keys, values, queries, and output projection. Trial outputs
use the fixed quantized values, including BF16 tails. For fitting queries
$\mathcal T$, normalized output distortion is
\begin{equation}
\begin{aligned}
E_t&=\max\!\left\{\frac{\|\mathbf y_t^\star\|_2^2}{D},\,\varepsilon\right\},\\[3pt]
\mathcal L(\Pi)
  &=\frac{1}{|\mathcal T|}\sum_{t\in\mathcal T}
    \frac{\|\widehat{\mathbf y}_t(\Pi)-\mathbf y_t^\star\|_2^2}{D E_t},
\end{aligned}
\label{eq:catr-output-loss}
\end{equation}
where $\varepsilon=10^{-12}$ sets the reference-energy floor per output
dimension. This corrected output NMSE measures the combined contribution
of all query heads after $\mathbf W_O$, including heads that share a KV
cache. It is the objective underlying both candidate selection and
destination scoring.

Keeping the value cache fixed does not remove value quantization from
the objective. Its error remains in the output residual, so regrouping
is evaluated by how corrected attention redistributes mass over the
actual cached values. Neither the cached values nor the output
projection is considered by key MSE alone.

\Needspace{12\baselineskip}
\subsection{Framework Overview}
\label{sec:catr-overview}

Figure~\ref{fig:catr-overview} shows the CATR pipeline: BF16 prefill,
correction-aware token regrouping, and autoregressive decoding. The
regrouping stage follows panels (a)--(c): arrival-order K blocks with
candidate swaps, candidate scoring, and capacity-constrained assignment.
Scoring uses sampled queries, quantized values, BF16 reference outputs,
and the output projection $\mathbf W_O$.

BF16 prefill processes all prompt tokens except the final one, supplying
queries and reference keys and values. From this $N$-token prefix, we retain
the last $n=\min(16,N)$ queries. With $u=\lfloor n/4\rfloor$, the first
$n-2u$ queries fit the grouping, while two sets of $u$ queries are used
only for diagnostics (typically $8+4+4$). For $n<4$, CATR keeps the
arrival-order layout. This input-specific search requires neither model
training nor an offline calibration dataset.

Each search uses the full causal context, including prior window updates
and visible BF16 tails. Original token indices preserve the causal mask
and key--value pairing. Separate modality pools restrict token exchanges
while attention spans both modalities.

\subsection{Correction-Aware Token Regrouping}
\label{sec:catr-regrouping}

\paragraph{(a) Arrival-order K blocks with candidate swaps.}
Within each modality pool, consecutive keys form blocks of $G=64$ tokens.
A search window contains $M=4$ blocks and reserves $m=4$ candidate slots per block.
Panel (b) scores and selects the movable tokens, while panel (c) jointly assigns them to the available slots.
The remaining tokens serve
as anchors.
We process each complete $256$-token window once in arrival order, first within the text pool and then within the visual pool. Other blocks retain their arrival-order layout, while incomplete blocks containing fewer than $64$ tokens remain in BF16 within each pool.

\begin{figure}[t]
  \centering
  \includegraphicwithgroup[width=\linewidth]{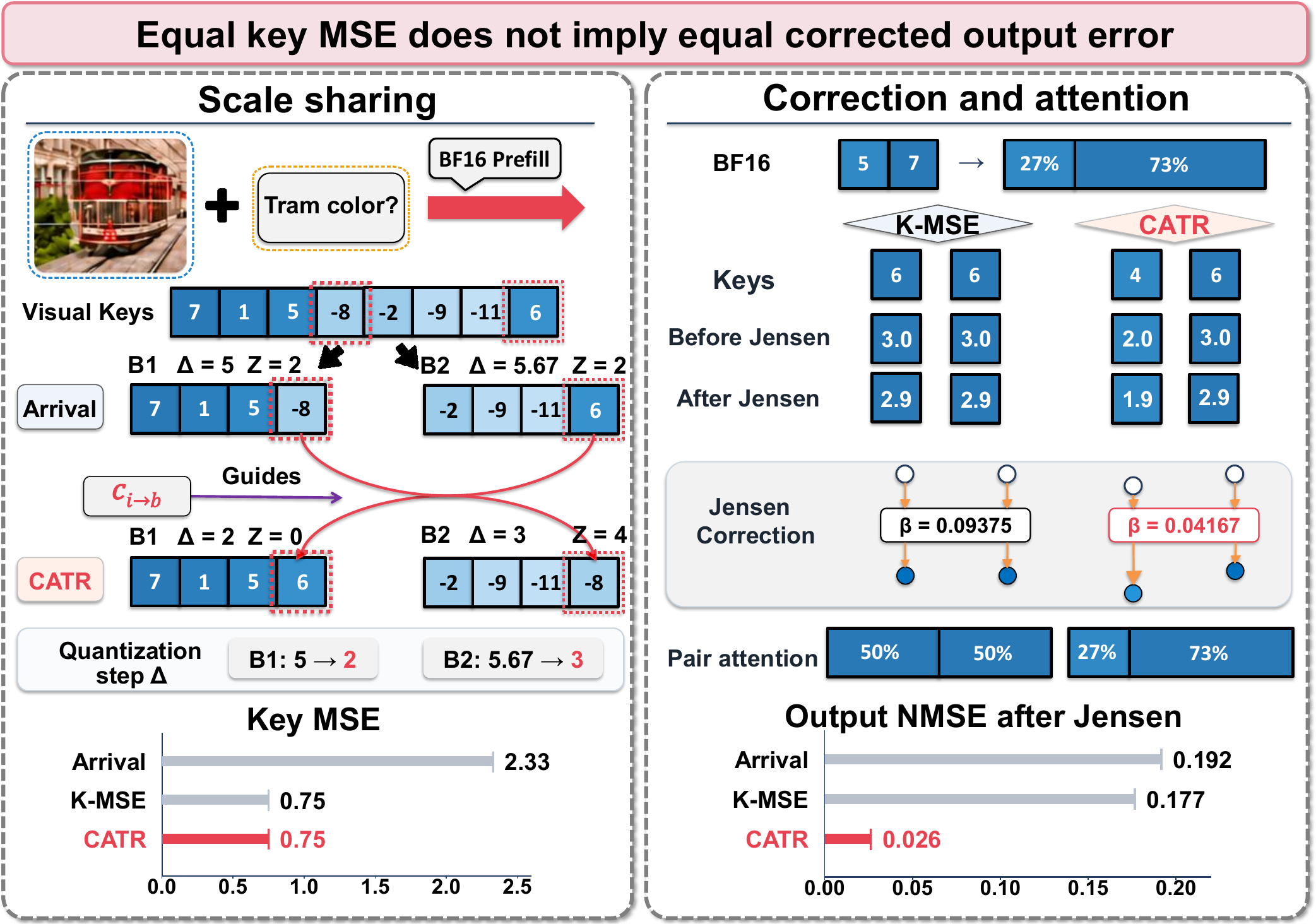}
  \caption{An INT2 example of scale sharing and corrected attention.
$\Delta$ denotes the quantization step, $Z$ the integer zero-point, $\beta$ the Jensen offset, and $c_{i\to b}$ the correction-aware cost (Eq.~\eqref{eq:catr-insertion-cost}).}
  \label{fig:catr-why-regroup}
\end{figure}

Figure~\ref{fig:catr-why-regroup} illustrates the reason for changing scale
sharing before evaluating corrected attention. On the left, exchanging
tokens changes both blocks' quantization grids. On the right, two layouts
with equal key MSE produce different corrected output NMSE.
For a fixed query, the shared Jensen offset preserves within-block logit differences and pairwise attention ratios, but cannot recover differences lost during key reconstruction.
In this example, pair attention is normalized over
keys $5$ and $7$, while output NMSE uses all eight keys. Logits are truncated to one decimal place.

\paragraph{(b) Candidate scoring.}
An exhaustive search over block memberships is combinatorial. CATR
instead scores candidate placements using one sensitivity evaluation
per window and trial-dependent corrected-logit changes.

To estimate output changes efficiently, we linearize Eq.~\eqref{eq:catr-output-loss} at
the current cache $\Pi_0$. Unless a partition or trial is specified, all
quantities below are evaluated at $\Pi_0$. The resulting first-order
estimate of the loss change is
\begin{equation}
\Delta\mathcal L
  \approx\sum_{t\in\mathcal T}\sum_h\sum_{i\in\mathcal V_t}
    g_{ti}^{(h)}\,\Delta\widetilde{s}_{ti}^{(h)} .
\label{eq:catr-linearization}
\end{equation}
The sensitivity $g_{ti}^{(h)}=\partial\mathcal L/\partial\widetilde{s}_{ti}^{(h)}$
propagates the output residual through the projection and softmax:
\begin{equation}
\begin{aligned}
\mathbf u_t^{(h)}
  &=\frac{2\bigl(\mathbf W_O^{(h)}\bigr)^{\top}
       (\widehat{\mathbf y}_t-\mathbf y_t^\star)}{|\mathcal T|\,D E_t},\\[3pt]
g_{ti}^{(h)}
  &=p_{ti}^{(h)}\,
    \bigl\langle\mathbf u_t^{(h)},
      \widehat{\mathbf v}_i^{(h)}-\mathbf o_t^{(h)}\bigr\rangle .
\end{aligned}
\label{eq:catr-logit-sensitivity}
\end{equation}
The centered value captures softmax competition across tokens. We hold
$g$ fixed for all trials in a window and set it to zero at masked
positions. The residual follows the BF16 output-projection path, with casts treated as identities in this continuous approximation.

We first select candidates by the \emph{corrected output risk} shown in
panel (b). With $s_{ti}^{(h)}$ denoting the original BF16 logit from
Eq.~\eqref{eq:prelim-logit-perturbation}, this risk is
\begin{equation}
r_i=\sum_{t\in\mathcal T}\sum_h
  \left|g_{ti}^{(h)}\bigl(\widetilde{s}_{ti}^{(h)}-s_{ti}^{(h)}\bigr)\right| .
\label{eq:catr-risk}
\end{equation}

The absolute value prevents contributions from different queries or
heads from canceling during selection. A large risk marks a token with
a large local effect, but does not prescribe whether or where it should move.
The top $m=4$ keys in each current block $B_b^0$ form $\mathcal C_b$,
with ties resolved by original token index. The remaining set
$A_b=B_b^0\setminus\mathcal C_b$ contains $60$ anchors. This yields
$16$ candidates in $\mathcal C=\bigcup_b\mathcal C_b$, with one shared
membership across KV heads.
Risk determines which keys can move, while the signed cost determines their destinations.
Keeping $G-m$ anchors
per block limits the search to $mM$ movable tokens, while each placement
cost still includes its effect on all destination anchors.

For candidate $i$ and destination $b$, we fit virtual quantizers to
$A_b$ and $A_b^{+i}=A_b\cup\{i\}$. Each trial recomputes the reconstructed
keys and the Jensen offset in Eq.~\eqref{eq:catr-corrected-logits}, using the
same rules as the final cache. For trial $i\to b$, the corrected-logit shifts are
\begin{equation}
\begin{aligned}
\Delta\widetilde{s}_{ti}^{(h)}
  &=\widetilde{s}_{ti}^{(h)}(A_b^{+i})-\widetilde{s}_{ti}^{(h)},\\[2pt]
\Delta\widetilde{s}_{tj}^{(h)}
  &=\widetilde{s}_{tj}^{(h)}(A_b^{+i})-\widetilde{s}_{tj}^{(h)}(A_b),\quad j\in A_b .
\end{aligned}
\label{eq:catr-trial-shifts}
\end{equation}
The candidate is compared against its current cached logit, whereas anchors use their anchor-only logits.
Weighting these shifts gives the
\emph{correction-aware cost}
\begin{equation}
c_{i\to b}=\sum_{t\in\mathcal T}\sum_h
\left[g_{ti}^{(h)}\Delta\widetilde{s}_{ti}^{(h)}
+\sum_{j\in A_b}g_{tj}^{(h)}\Delta\widetilde{s}_{tj}^{(h)}\right].
\label{eq:catr-insertion-cost}
\end{equation}
The two terms account for the candidate and destination anchors.
The anchor-only baseline is common to all assignments and cancels in
their comparison. This signed first-order estimate is not an NMSE and
omits interactions among simultaneous insertions.

\paragraph{(c) Capacity-constrained assignment.}
The costs form a $16\times4$ matrix. Let binary $x_{ib}$ indicate whether
candidate $i$ is assigned to block $b$. The capacity constraints give
\begin{equation}
\begin{aligned}
\min_{\mathbf X}\quad
  &\sum_{i\in\mathcal C}\sum_{b=1}^{M}c_{i\to b}\,x_{ib}\\[3pt]
\text{s.t.}\quad
  &\sum_{b=1}^{M}x_{ib}=1,\quad i\in\mathcal C,\\[2pt]
  &\sum_{i\in\mathcal C}x_{ib}=m,\quad b=1,\ldots,M,\\[2pt]
  &x_{ib}\in\{0,1\},\quad i\in\mathcal C,\ b=1,\ldots,M .
\end{aligned}
\label{eq:catr-assignment}
\end{equation}

Each row of $\mathbf X$ chooses a destination, while each column fills
the same number of vacated slots.
These constraints coordinate candidate assignments, since independently choosing the cheapest block for each token could violate capacity.
An exact augmenting-path solver minimizes this additive objective,
breaking ties by token index and block order. Original destinations
remain feasible, with no reward or penalty for movement. The selected
assignment $\mathbf X^\star$ defines the regrouped K blocks:
\begin{equation}
B_b^{\mathrm{new}}
  =A_b\cup\{i\in\mathcal C:x_{ib}^\star=1\},
  \qquad |B_b^{\mathrm{new}}|=G .
\label{eq:catr-repacked-block}
\end{equation}
Changed blocks are re-encoded with all $G$ assigned keys, while unchanged blocks are reused.
Each window receives one assignment round without
an improvement gate. The final quantization grid includes interactions
among assigned keys, so the actual nonlinear NMSE need not decrease
at every update.

\subsection{Autoregressive Decoding}
\label{sec:catr-decoding}

The rightmost stage of Fig.~\ref{fig:catr-overview} reads regrouped K and fixed
V, respectively. Keys share per-channel scales across $64$ tokens, while each value
token is quantized independently over its rotated channels.
Packing $64$ values together shares storage rather than quantization
scales. Original token indices retain key--value correspondence and
causal masking throughout autoregressive decoding.

The final prompt token and generated tokens are appended to the text
pool. Pending KV states are quantized in arrival order when their buffers
reach $64$ tokens, without rerunning CATR. For each query, we apply the
Jensen offsets to quantized-key logits, then causal softmax, value
aggregation, and the original output projection. BF16 keys receive zero
correction. The persistent KV footprint, including metadata and BF16 buffers,
matches the arrival-order codec. Fitting queries and trials require
temporary memory and conversion work.

\begin{table*}[!t]
    \centering
    \caption{Comparison under method-specific configurations.
    Best and second-best results among quantized methods are highlighted in bold and underlined.
    BF16 and CATR rows are shaded gray and blue.
    The effective KV bitwidth of CATR is highlighted in red.}
    \label{tab:main_method_specific}
    \footnotesize
    \setlength{\tabcolsep}{4pt}
    \renewcommand{\arraystretch}{1.0}
    \renewcommand{\multirowsetup}{\centering}

    \begin{tabular}{ccccccccc}
        \toprule
        Model
        & Method
        & AI2D$\uparrow$
        & DocVQA$\uparrow$
        & MMStar$\uparrow$
        & OCRBench$\uparrow$
        & ScienceQA$\uparrow$
        & Avg$\uparrow$
        & Effective Bitwidth$\downarrow$ \\

        \midrule

        \multirow{6}{*}{Qwen3-VL-2B-Instruct}
        & \cellcolor{bfgray}BF16
        & \cellcolor{bfgray}76.52
        & \cellcolor{bfgray}91.81
        & \cellcolor{bfgray}55.20
        & \cellcolor{bfgray}84.60
        & \cellcolor{bfgray}87.75
        & \cellcolor{bfgray}79.18
        & \cellcolor{bfgray}16.00 \\

        & KIVI
        & 70.92 & \underline{90.80} & 52.67
        & 81.90 & 82.50
        & 75.76 & 4.20 \\

        & DKVQ
        & \textbf{74.71} & 89.95 & 53.40
        & \underline{82.20} & 83.24
        & \underline{76.70} & 3.89 \\

        & OScaR
        & 70.34 & 90.38 & \underline{53.60}
        & 81.70 & \underline{85.47}
        & 76.30 & 4.41 \\

        & AKVQ-VL
        & 71.44 & 88.91 & 52.93
        & 81.00 & 83.79
        & 75.61 & \underline{3.88} \\

        & \cellcolor{oursblue}\textbf{CATR (Ours)}
        & \cellcolor{oursblue}\underline{72.18}
        & \cellcolor{oursblue}\textbf{91.00}
        & \cellcolor{oursblue}\textbf{55.08}
        & \cellcolor{oursblue}\textbf{83.50}
        & \cellcolor{oursblue}\textbf{86.42}
        & \cellcolor{oursblue}\textbf{77.64}
        & \cellcolor{oursblue}\textcolor{red}{\textbf{3.31}} \\

        \midrule

        \multirow{6}{*}{Qwen3-VL-4B-Instruct}
        & \cellcolor{bfgray}BF16
        & \cellcolor{bfgray}82.35
        & \cellcolor{bfgray}94.70
        & \cellcolor{bfgray}62.40
        & \cellcolor{bfgray}87.50
        & \cellcolor{bfgray}93.26
        & \cellcolor{bfgray}84.04
        & \cellcolor{bfgray}16.00 \\

        & KIVI
        & \textbf{81.99} & 94.12 & 60.87
        & 85.90 & 92.46
        & 83.07 & 4.20 \\

        & DKVQ
        & 81.83 & 93.45 & 61.00
        & 85.40 & 92.22
        & 82.78 & 3.89 \\

        & OScaR
        & \underline{81.87} & \underline{94.25}
        & 62.40 & \textbf{87.00}
        & \underline{92.96}
        & \textbf{83.70} & 4.41 \\

        & AKVQ-VL
        & 81.70 & 93.97 & \underline{62.67}
        & 85.50 & 92.56
        & 83.28 & \underline{3.85} \\

        & \cellcolor{oursblue}\textbf{CATR (Ours)}
        & \cellcolor{oursblue}81.77
        & \cellcolor{oursblue}\textbf{94.59}
        & \cellcolor{oursblue}\textbf{62.93}
        & \cellcolor{oursblue}\underline{86.10}
        & \cellcolor{oursblue}\textbf{93.01}
        & \cellcolor{oursblue}\underline{83.68}
        & \cellcolor{oursblue}\textcolor{red}{\textbf{3.31}} \\

        \midrule

        \multirow{6}{*}{InternVL3.5-4B}
        & \cellcolor{bfgray}BF16
        & \cellcolor{bfgray}80.57
        & \cellcolor{bfgray}91.48
        & \cellcolor{bfgray}64.78
        & \cellcolor{bfgray}83.40
        & \cellcolor{bfgray}96.48
        & \cellcolor{bfgray}83.34
        & \cellcolor{bfgray}16.00 \\

        & KIVI
        & 80.08 & \underline{90.57} & 62.53
        & 80.50 & \underline{97.47}
        & 82.23 & 3.52 \\

        & DKVQ
        & 80.12 & 90.19 & \textbf{62.93}
        & \underline{81.40} & 97.37
        & \underline{82.40} & 3.40 \\

        & OScaR
        & 80.15 & \textbf{90.78} & \textbf{62.93}
        & \textbf{81.70} & \textbf{97.52}
        & \textbf{82.62} & 3.44 \\

        & AKVQ-VL
        & \textbf{80.38} & 90.08 & 62.13
        & 80.10 & 97.32
        & 82.00 & \underline{3.37} \\

        & \cellcolor{oursblue}\textbf{CATR (Ours)}
        & \cellcolor{oursblue}\underline{80.34}
        & \cellcolor{oursblue}90.22
        & \cellcolor{oursblue}\underline{62.60}
        & \cellcolor{oursblue}80.00
        & \cellcolor{oursblue}97.22
        & \cellcolor{oursblue}82.08
        & \cellcolor{oursblue}\textcolor{red}{\textbf{2.66}} \\

        \bottomrule
    \end{tabular}
\end{table*}

\begin{table*}[!t]
    \centering
    \caption{Comparison under a matched 2-bit configuration.
    BF16 is included as an unconstrained full-precision reference.
    Best and second-best results among quantized methods are highlighted in bold and underlined.
    }
    \label{tab:main_common}
    \footnotesize
    \setlength{\tabcolsep}{4pt}
    \renewcommand{\arraystretch}{1.0}
    \renewcommand{\multirowsetup}{\centering}

    \begin{tabular}{ccccccccc}
        \toprule
        Model
        & Method
        & KV Format
        & AI2D$\uparrow$
        & DocVQA$\uparrow$
        & MMStar$\uparrow$
        & OCRBench$\uparrow$
        & ScienceQA$\uparrow$
        & Avg$\uparrow$ \\

        \midrule

        \multirow{6}{*}{Qwen3-VL-2B-Instruct}
        & \cellcolor{bfgray}BF16
        & \cellcolor{bfgray}BF16
        & \cellcolor{bfgray}76.52
        & \cellcolor{bfgray}91.81
        & \cellcolor{bfgray}55.20
        & \cellcolor{bfgray}84.60
        & \cellcolor{bfgray}87.75
        & \cellcolor{bfgray}79.18 \\

        & KIVI
        & INT2
        & 70.08 & \textbf{90.93} & \underline{52.40}
        & \textbf{83.80} & 81.76
        & \underline{75.79} \\

        & DKVQ
        & INT2
        & \underline{71.92} & 89.82 & 51.40
        & 81.60 & 80.71
        & 75.09 \\

        & OScaR
        & INT2
        & 67.10 & \underline{90.56} & 51.53
        & 78.20 & \underline{84.58}
        & 74.39 \\

        & AKVQ-VL
        & INT2
        & 70.79 & 89.38 & 52.20
        & 75.20 & 84.09
        & 74.33 \\

        & \cellcolor{oursblue}\textbf{CATR (Ours)}
        & \cellcolor{oursblue}INT2
        & \cellcolor{oursblue}\textbf{74.22}
        & \cellcolor{oursblue}90.21
        & \cellcolor{oursblue}\textbf{55.00}
        & \cellcolor{oursblue}\underline{82.40}
        & \cellcolor{oursblue}\textbf{86.91}
        & \cellcolor{oursblue}\textbf{77.75} \\

        \midrule

        \multirow{6}{*}{Qwen3-VL-4B-Instruct}
        & \cellcolor{bfgray}BF16
        & \cellcolor{bfgray}BF16
        & \cellcolor{bfgray}82.35
        & \cellcolor{bfgray}94.70
        & \cellcolor{bfgray}62.40
        & \cellcolor{bfgray}87.50
        & \cellcolor{bfgray}93.26
        & \cellcolor{bfgray}84.04 \\

        & KIVI
        & INT2
        & \underline{81.74} & 94.20 & 60.60
        & \textbf{86.10} & 92.56
        & \underline{83.04} \\

        & DKVQ
        & INT2
        & 80.80 & 93.58 & 59.00
        & \underline{85.80} & 91.42
        & 82.12 \\

        & OScaR
        & INT2
        & 81.61 & \underline{94.33} & 61.33
        & 84.90 & \underline{93.01}
        & \underline{83.04} \\

        & AKVQ-VL
        & INT2
        & 81.67 & 94.12 & \underline{61.60}
        & 84.10 & 92.86
        & 82.87 \\

        & \cellcolor{oursblue}\textbf{CATR (Ours)}
        & \cellcolor{oursblue}INT2
        & \cellcolor{oursblue}\textbf{82.22}
        & \cellcolor{oursblue}\textbf{94.37}
        & \cellcolor{oursblue}\textbf{62.80}
        & \cellcolor{oursblue}85.00
        & \cellcolor{oursblue}\textbf{93.26}
        & \cellcolor{oursblue}\textbf{83.53} \\

        \midrule

        \multirow{6}{*}{InternVL3.5-4B}
        & \cellcolor{bfgray}BF16
        & \cellcolor{bfgray}BF16
        & \cellcolor{bfgray}80.57
        & \cellcolor{bfgray}91.48
        & \cellcolor{bfgray}64.78
        & \cellcolor{bfgray}83.40
        & \cellcolor{bfgray}96.48
        & \cellcolor{bfgray}83.34 \\

        & KIVI
        & INT2
        & 80.08 & 90.85 & 64.01
        & \underline{82.10} & \textbf{96.53}
        & 82.71 \\

        & DKVQ
        & INT2
        & \textbf{80.57} & 90.27 & 63.03
        & \textbf{82.20} & 96.28
        & 82.47 \\

        & OScaR
        & INT2
        & \textbf{80.57} & 90.90 & \textbf{65.37}
        & 81.70 & 96.38
        & \underline{82.98} \\

        & AKVQ-VL
        & INT2
        & 80.38 & \underline{90.93} & 64.61
        & 82.00 & 96.33
        & 82.85 \\

        & \cellcolor{oursblue}\textbf{CATR (Ours)}
        & \cellcolor{oursblue}INT2
        & \cellcolor{oursblue}\underline{80.51}
        & \cellcolor{oursblue}\textbf{91.03}
        & \cellcolor{oursblue}\underline{65.07}
        & \cellcolor{oursblue}\textbf{82.20}
        & \cellcolor{oursblue}\underline{96.43}
        & \cellcolor{oursblue}\textbf{83.05} \\

        \bottomrule
    \end{tabular}
\end{table*}

\section{Experiments}
\label{sec:experiments}

\subsection{Experimental Setup}
\label{sec:experimental_setup}

\paragraph{Models and Benchmarks.}
We evaluate CATR on three vision-language models from two model families, including Qwen3-VL-2B-Instruct and Qwen3-VL-4B-Instruct~\cite{bai2025qwen3vl}, as well as InternVL3.5-4B~\cite{wang2025internvl35}.
These models span different parameter scales and architectural designs, allowing us to assess the generality of CATR across different VLM families and model sizes.
To evaluate the effectiveness of CATR for quantized VLM inference, we conduct experiments on five widely used vision-language benchmarks, covering a range of visual understanding and reasoning capabilities.
Specifically, OCRBench~\cite{liu2024ocrbench} evaluates visual text recognition across diverse text-centric scenarios, while DocVQA~\cite{mathew2021docvqa} assesses document understanding through question answering over document images.
AI2D~\cite{kembhavi2016ai2d} evaluates diagram comprehension, while ScienceQA~\cite{lu2022learn} assesses scientific reasoning involving visual and textual information.
MMStar~\cite{chen2024mmstar} further evaluates general multimodal understanding across diverse visual perception and reasoning tasks.
Together, these benchmarks provide complementary evaluations of specialized visual understanding and general multimodal reasoning.

\paragraph{Baselines.}
We compare CATR against four representative KV-cache quantization methods, including KIVI~\cite{liu2024kivi}, DKVQ~\cite{fan2026dkvq}, OScaR~\cite{su2026oscar}, and AKVQ-VL~\cite{su2025akvqvl}, with BF16 serving as the unquantized reference.
We consider two complementary evaluation settings.
First, we retain each baseline's native quantization scheme and report both task performance and effective KV bitwidth to characterize the trade-off between accuracy and actual KV-cache storage overhead.
Second, we evaluate all quantized methods under a matched 2-bit setting, using INT2 quantization and matching the number of BF16-retained tokens across methods where applicable.
The effective bitwidth accounts for quantized KV-cache entries, high-precision tokens, quantization parameters, and other persistent metadata, providing a more comprehensive measure of actual KV-cache storage cost.
Detailed implementation and evaluation configurations are provided in the \hyperref[sec:supp-catr-experiments]{supplementary material}.

\subsection{Main Results}
\label{sec:main_results}

\paragraph{Accuracy and Storage under Method-Specific Configurations.}
CATR improves storage efficiency by regrouping existing K tokens within modality-specific pools, without increasing the number of KV entries or quantization blocks.
It reassigns four candidate tokens within each 64-token block while keeping the remaining 60 fixed, preserving block capacity and introducing no additional KV payload.
The quantization bitwidth remains unchanged.
Table~\ref{tab:main_method_specific} reports the results under method-specific configurations.
On Qwen3-VL-2B-Instruct, CATR achieves 77.64\% average accuracy, outperforming DKVQ by 0.94\%.
More importantly, it achieves the lowest effective KV bitwidth of 3.31 bits, reducing storage by 14.7\% compared with AKVQ-VL at 3.88 bits.
Compared with BF16, CATR incurs only a 1.54\% accuracy drop while reducing KV-cache storage by 79.3\%, and achieves the best results among quantized methods on four of the five benchmarks.

\paragraph{Comparison under a Matched 2-bit Configuration.}
Table~\ref{tab:main_common} compares different methods under a matched INT2 configuration, with the number of BF16 tokens retained at full precision aligned where applicable.
CATR separates visual and textual K tokens and regroups them according to the attention output error after Jensen correction, allowing tokens that share quantization parameters to better preserve downstream attention outputs.
This improves quantization quality without increasing the nominal precision.
On Qwen3-VL-2B-Instruct, CATR achieves an average score of 77.75\%, outperforming the strongest quantized baseline, KIVI, by 1.96\%.
It achieves the best results among quantized methods on AI2D, MMStar, and ScienceQA, while KIVI performs better on DocVQA and OCRBench.
Overall, CATR achieves the highest average score among quantized methods and trails the BF16 reference by only 1.43\%.

\begin{table}[t]
    \centering
    \caption{Comparison of token regrouping strategies.
    Jensen-corrected output NMSE is evaluated using diagnostic queries.}
    \label{tab:regrouping}
    \footnotesize
    \setlength{\tabcolsep}{3pt}
    \renewcommand{\arraystretch}{1.1}

    \begin{tabular}{@{}ccccc@{}}
        \toprule
        \multirow{2}{*}{Method}
        & \multicolumn{2}{c}{Corrected Output NMSE$\downarrow$}
        & \multicolumn{2}{c}{Benchmark Score$\uparrow$} \\

        \cmidrule(lr){2-3}
        \cmidrule(lr){4-5}

        & AI2D & MMStar
        & AI2D & MMStar \\

        \midrule

        Arrival
        & 0.2736 & 0.3100
        & 71.66 & 54.30 \\

        Random
        & 0.2739 & 0.3109
        & 72.05 & 54.27 \\

        K-MSE
        & 0.2738 & 0.3102
        & 72.09 & 54.49 \\

        \midrule

        \textbf{CATR}
        & \textbf{0.2730} & \textbf{0.3095}
        & \textbf{72.18} & \textbf{55.08} \\

        \bottomrule
    \end{tabular}
\end{table}

\subsection{Ablation Studies and Analysis}
\label{sec:ablation}

\paragraph{Comparison of Token Regrouping Strategies.}
We compare four token regrouping strategies on Qwen3-VL-2B-Instruct to more directly examine the effect of different grouping criteria.
Arrival preserves the original token order, while Random performs random regrouping over 256 tokens.
K-MSE selects four movable candidates from each 64-token block and determines their assignments based on key reconstruction error.
CATR uses the same candidate selection and block capacity as K-MSE, but determines assignments based on a first-order estimate of the corrected attention-layer output error.
Specifically, its assignment cost accounts for quantization-induced logit residuals, Jensen correction, and the resulting effects on other members sharing the same quantization parameters.
All strategies use the same quantization format and block capacity.
Table~\ref{tab:regrouping} reports the benchmark scores and corrected output NMSE evaluated using independent diagnostic queries.
CATR achieves the best benchmark performance and the lowest corrected output NMSE on both datasets.
In contrast, K-MSE does not reduce the corrected output NMSE compared with Arrival, indicating that minimizing key reconstruction error alone does not necessarily improve the corrected attention output.
These results support the use of correction-aware, output-sensitive regrouping that explicitly accounts for shared-member effects.

\paragraph{Effect of Modality Separation.}
We compare arrival-order grouping and CATR under mixed and
modality-separated key pools in a $2\times2$ ablation on
Qwen3-VL-2B-Instruct.
All variants share 2-bit K/V quantizers with 64-token key blocks and per-token value quantization, identical quantized and high-precision token sets, and equal cache storage, including metadata.
Jensen correction remains enabled during evaluation.
Table~\ref{tab:modality_separation} shows that modality separation
improves Avg under both grouping rules, while regrouping improves
Avg only with separation.
The gain from modality separation is larger with CATR
than with arrival-order grouping, suggesting that the two
components reinforce each other.
These results suggest complementary roles for modality separation
and regrouping.

\paragraph{Effect of Correction-Aware Scoring and Shared-Member Effects.}
We conduct this ablation on Qwen3-VL-2B-Instruct by separately removing correction-aware scoring and shared-member effects from CATR.
The former ablation scores proposals using uncorrected logits, while the latter omits changes to other members of the destination group.
Jensen correction remains enabled during the evaluation, with all quantization, storage, and search settings fixed.
Ablations reduce accuracy on both benchmarks, as shown in Table~\ref{tab:scoring_ablation}, supporting the inclusion of both terms in proposal scoring.

\begin{table}[t]
    \centering
    \caption{Ablation of modality separation and token regrouping. CATR combines modality-separated key groups with correction-aware regrouping.}
    \label{tab:modality_separation}
    \footnotesize
    \setlength{\tabcolsep}{5pt}
    \renewcommand{\arraystretch}{1.1}
    \begin{tabular}{lccc}
        \toprule
        Configuration
        & AI2D$\uparrow$
        & MMStar$\uparrow$
        & Avg$\uparrow$ \\
        \midrule
        Mixed Arrival
        & 71.02 & 54.12 & 62.57 \\
        Separated Arrival
        & 71.66 & 54.30 & 62.98 \\
        Mixed CATR
        & 71.21 & 53.59 & 62.40 \\
        \midrule
        CATR
        & \textbf{72.18}
        & \textbf{55.08}
        & \textbf{63.63} \\
        \bottomrule
    \end{tabular}
\end{table}

\begin{table}[t]
    \centering
    \caption{Effect of correction-aware scoring and shared-member
    effects.
    Jensen correction remains enabled during evaluation.
    Metrics follow Table~\ref{tab:modality_separation},
    and CATR reuses the configuration and results.}
    \label{tab:scoring_ablation}
    \footnotesize
    \setlength{\tabcolsep}{5pt}
    \renewcommand{\arraystretch}{1.1}
    \begin{tabular}{lccc}
        \toprule
        Configuration
        & AI2D$\uparrow$
        & MMStar$\uparrow$
        & Avg$\uparrow$ \\
        \midrule
        CATR
        & \textbf{72.18}
        & \textbf{55.08}
        & \textbf{63.63} \\
        \midrule
        w/o Correction-Aware
        & 71.44 & 54.21 & 62.83 \\
        w/o Shared-Member
        & 71.41 & 54.44 & 62.93 \\
        \bottomrule
    \end{tabular}
\end{table}

\subsection{Efficiency Evaluation}
\label{sec:efficiency}

\begin{figure}[t]
  \centering
  \includegraphics[width=\linewidth]{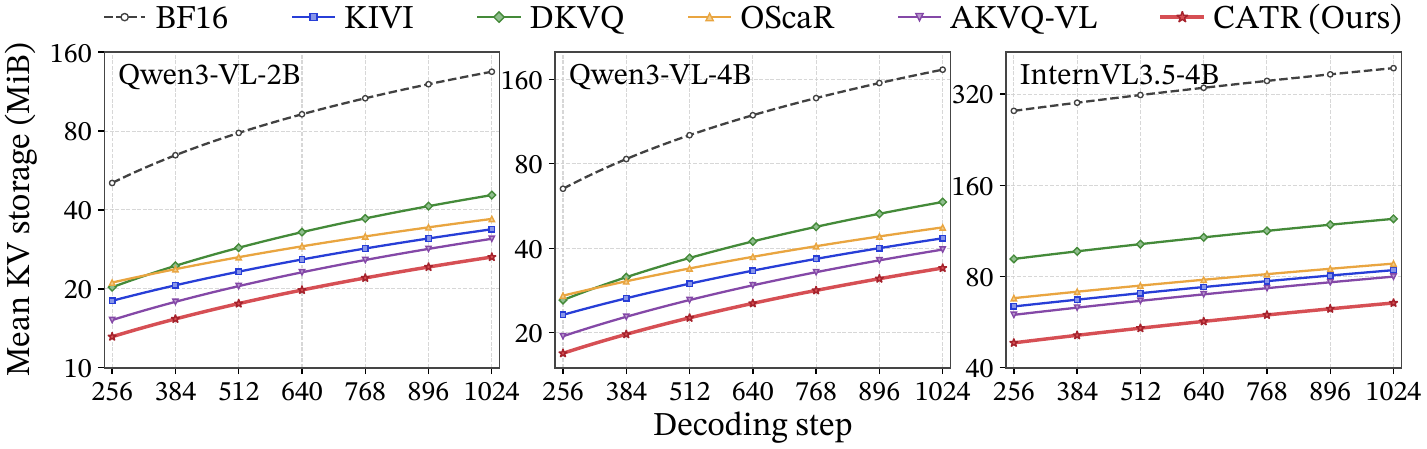}
  \caption{KV cache storage during decoding.
  Mean KV-cache storage in MiB on Qwen3-VL-2B-Instruct, Qwen3-VL-4B-Instruct, and InternVL3.5-4B.
  CATR requires the least storage among the compared methods at every measured decoding step.}
  \label{fig:kv_storage}
\end{figure}

\paragraph{KV Cache Storage.}
We compare mean KV-cache storage on Qwen3-VL-2B-Instruct, Qwen3-VL-4B-Instruct, and InternVL3.5-4B at decoding steps from 256 to 1,024.
As shown in Fig.~\ref{fig:kv_storage}, CATR requires the least storage among all compared methods at every measured step across the three models.
Its absolute storage savings over BF16 increase as decoding proceeds, while its advantage over the other low-bit quantizers persists throughout the evaluated range.

\paragraph{Efficiency Analysis.}

We evaluate CATR on Qwen3-VL-2B-Instruct and Qwen3-VL-4B-Instruct using a single RTX A6000 GPU (48\,GB) at batch size one. Baselines include BF16 fused SDPA, adapted OScaR CUDA kernels, and an optimized DKVQ reproduction. Using two image--text inputs (445/326 tokens), we measure throughput at generated prefixes $L\in\{16,32,64,128\}$. We report the best of four warmed repetitions, selected at $L=128$ and retained across prefixes. Timing includes cache maintenance and Jensen correction, excluding prefill, initial regrouping, the first-token interval, and graph capture.

\begin{figure}[t]
    \centering
    \includegraphics[width=\linewidth]{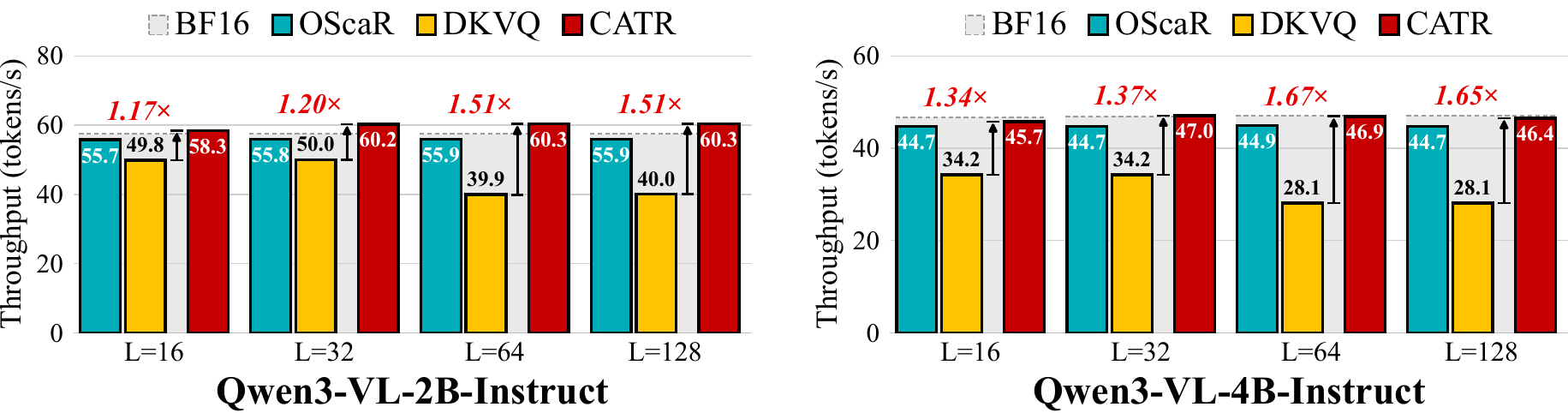}
    \caption{
        Decoding throughput across generated prefix lengths.
        $L$ denotes the generated prefix length.
        Gray backgrounds indicate BF16 throughput, and arrows
        show CATR/DKVQ speedups.
        Results use batch size one and the best of four warmed repetitions.
    }
    \label{fig:efficiency}
\end{figure}

As shown in Fig.~\ref{fig:efficiency}, CATR outperforms the evaluated quantized baselines across all prefixes, achieving up to $1.67\times$ and $1.08\times$ speedups over DKVQ and OScaR, respectively.
At $L=128$, it reaches 60.3 tokens/s and 46.4 tokens/s on the two models, remaining competitive with BF16.
The throughput gains persist across different prefix lengths, indicating that CATR maintains efficient decoding as the generated sequence grows.
These results demonstrate that CATR sustains high decoding throughput while using correction-aware token regrouping.

\section{Conclusion}
\label{sec:conclusion}

In this paper, we studied which tokens should share a scale in extremely low-bit KV cache quantization for VLMs.
Since the Jensen bias correction is constant within a block, the error that remains after correction depends on block membership, which key reconstruction error alone does not capture.
We therefore proposed CATR, which regroups keys through bounded token exchanges among fixed-capacity blocks, guided by the attention-layer output error after correction.
Requiring neither training nor calibration data, it attains the lowest effective KV bitwidth among the compared methods with comparable or higher accuracy on five multimodal benchmarks.

One limitation of this work is that our evaluation focuses on the 2-bit setting, where quantization error is largest and scale sharing matters most.
The formulation itself does not depend on the bitwidth, but its benefit at higher bitwidths has yet to be examined.
We leave higher-bit and mixed-precision settings to future work.

\section{LLM Usage Statement}
We used OpenAI's ChatGPT to assist with language polishing and minor refinements of author-written code.
We reviewed and verified AI-assisted modifications and take full responsibility for this work.

{\small
\bibliographystyle{ieeenat_fullname}
\bibliography{main}
}

\clearpage
\appendix
\twocolumn[{%
  \pdfbookmark[0]{Appendix}{appendix-start}
  \begin{center}\Large\bfseries Appendix\end{center}
  \vspace{8pt}
}]
\raggedbottom
\section{Experimental Setup and Evaluation Details}
\label{sec:supp-catr-experiments}

\subsection{Rationale for the Two Comparisons}

CATR regroups keys within fixed-capacity blocks in each modality pool to reduce attention-layer output distortion after Jensen correction. Tables~\ref{tab:main_method_specific} and~\ref{tab:main_common} of the main paper evaluate the complete KV-cache methods under two settings. Table~\ref{tab:main_method_specific} reports benchmark scores and effective KV bitwidth under each method's own configuration to characterize the trade-off between task performance and persistent cache storage. Table~\ref{tab:main_common} compares benchmark scores at a common nominal INT2 precision, with BF16 retention aligned where the methods support comparable policies.

Section~\ref{sec:ablation} examines the effect of regrouping under a common quantization format and key-block capacity. Table~\ref{tab:regrouping} compares arrival-order grouping, random regrouping, K-MSE, and CATR on AI2D and MMStar. It reports task scores alongside Jensen-corrected output NMSE measured on prefill queries held out from fitting. K-MSE scores candidate placements by key reconstruction error. CATR estimates how each placement changes the corrected attention-layer output, accounting for changes to both the candidate and the other keys in its destination block.

\subsection{Method-Specific Configurations}

Table~\ref{tab:main_method_specific} compares CATR, KIVI, DKVQ, OScaR, and AKVQ-VL on Qwen3-VL-2B-Instruct, Qwen3-VL-4B-Instruct, and InternVL3.5-4B, with BF16 as the unquantized reference. Each quantized method uses its own quantization granularity, BF16 retention policy, and cache representation. For example, KIVI uses 2-bit keys and values, a group size of 32, and a BF16 residual length of 128 tokens in the Qwen3-VL runs. We report the five benchmark scores and their mean alongside the effective KV bitwidth for each configuration.

For the main-paper rows, we account for persistent KV cache storage immediately before the first answer token is generated. For each example $x$ included in the storage calculation, $B_x$ denotes the accounted persistent cache size in bytes and $N_x$ denotes the number of original key and value scalars represented by that cache. The effective KV bitwidth, in bits per original KV scalar, is
\[
b_{\mathrm{eff}} = \frac{8\sum_x B_x}{\sum_x N_x}.
\]
This aggregate weights each example by the number of KV scalars it represents. The byte count includes the quantized payload, retained BF16 entries, quantization parameters, and persistent metadata. Workspaces used during cache conversion and decoding are transient.

For InternVL3.5-4B in Table~\ref{tab:main_method_specific}, the DKVQ entry is a lower bound derived from the encoded format, and the AKVQ-VL entry uses an estimate for packed-value storage.

Table~\ref{tab:supp-catr-method-specific} extends the method-specific comparison to Qwen3-VL-8B-Instruct and Molmo-7B-O. The added rows use the effective KV bitwidths reported for their respective evaluation runs.

\subsection{Matched INT2 Configuration}

All quantized KV entries in Tables~\ref{tab:main_common} and~\ref{tab:supp-catr-matched} use INT2. We align BF16 retention across methods where they support comparable retention policies. For InternVL3.5-4B, the quantized methods share a common budget for the recent BF16 buffer. The BF16 row serves as the unquantized reference.

As in Table~\ref{tab:main_method_specific}, CATR scores candidate placements by their estimated effect on the attention-layer output after Jensen correction and solves a capacity-constrained assignment. On Qwen3-VL-2B-Instruct, CATR achieves a mean score of 77.75\% across the five benchmarks, compared with 75.79\% for KIVI, the highest-scoring quantized baseline on this model. The reported means differ by 1.96 points. CATR scores higher on AI2D, MMStar, and ScienceQA, and KIVI scores higher on DocVQA and OCRBench.

\subsection{Evaluation Protocol}

Within each model-specific evaluation run, all methods use the same question IDs, image preprocessing, chat template, task prompts, greedy decoding settings, stopping rules, and scorer. CATR uses queries from the BF16 prefill of the current input to regroup cached keys before any answer token is generated.

We evaluate 3,088 AI2D test questions, 5,349 DocVQA validation questions, 1,500 MMStar questions, 1,000 OCRBench questions, and 2,017 ScienceQA test questions with images. In the main-paper runs, generation is capped at 16 new tokens per question for AI2D and ScienceQA, 32 for DocVQA, and 128 for MMStar and OCRBench.

For AI2D and ScienceQA, we extract the predicted option and score it by exact match. For OCRBench, we use the benchmark's answer matcher to compute item-level accuracy. For DocVQA, we report ANLS.

\section{Derivation of CATR}
\label{sec:supp-catr-derivation}

\begingroup
\edef\catrrestoreequation{\noexpand\setcounter{equation}{\number\value{equation}}}
\setcounter{equation}{0}
\renewcommand{\theequation}{\thesection.\arabic{equation}}
\renewcommand{\theHequation}{catrsupp.\thesection.\arabic{equation}}

\subsection{Quantization Noise and the Jensen Offset}

Consider a query head of dimension $d$. For a quantized key block $B$, let $\mathbf q'_t=\mathbf R\mathbf q_t$ be the rotated query and let $e_{i,c}=[\mathbf R(\widehat{\mathbf k}_i(B)-\mathbf k_i)]_c$ be the reconstruction error of key $i$ in rotated channel $c$. The rotation is orthogonal, so it preserves the query--key dot product. Conditional on the query and the fitted quantization grid, we model the channel errors as independent uniforms on $[-\widetilde\Delta_{B,c}/2,\widetilde\Delta_{B,c}/2]$. A channel with zero effective step contributes zero. The logit error and its variance are then
\begin{equation}
\begin{aligned}
\delta_{ti}(B)
  &=\widehat s_{ti}(B)-s_{ti}
  =\frac{1}{\sqrt d}\sum_{c=1}^{d}q'_{t,c}e_{i,c},\\
\operatorname{Var}[\delta_{ti}(B)]
  &=\frac{1}{d}\sum_{c=1}^{d}(q'_{t,c})^2\operatorname{Var}(e_{i,c})\\
  &=\frac{1}{12d}\sum_{c=1}^{d}(q'_{t,c})^2\widetilde\Delta_{B,c}^{\,2}.
\end{aligned}
\label{eq:supp-catr-logit-variance}
\end{equation}

Following Tuncer et al.~\cite{tuncer2026jensen}, the exact offset under this noise model is the log moment-generating function evaluated at one. Independence factorizes the exponential moment over channels. With $a_c=q'_{t,c}\widetilde\Delta_{B,c}/(2\sqrt d)$, integration over the uniform error in channel $c$ gives $\sinh(a_c)/a_c$, whose value at zero is defined by continuity. Keeping the quadratic term gives the offset used in Eq.~\eqref{eq:catr-corrected-logits} of the main paper.
\begin{equation}
\begin{aligned}
\beta^{\mathrm{exact}}_{t,B}
  &=\log\mathbb E[\exp(\delta_{ti}(B))]
    =\sum_{c=1}^{d}\log\frac{\sinh(a_c)}{a_c},\\
\log\frac{\sinh(a_c)}{a_c}
  &=\frac{a_c^2}{6}+O(a_c^4),\\
\beta_{t,B}
  &=\frac12\operatorname{Var}[\delta_{ti}(B)]
    =\frac{1}{24d}\sum_{c=1}^{d}(q'_{t,c})^2\widetilde\Delta_{B,c}^{\,2}.
\end{aligned}
\label{eq:supp-catr-jensen}
\end{equation}

Under the assumed model, subtracting the exact offset restores the expected \emph{unnormalized} attention weight to $\exp(s_{ti})$. The normalized weights also depend on the random softmax denominator, so unbiased normalized attention does not follow from this identity. For a fixed query and head, all visible keys in the same block receive the same deployed offset. The correction therefore preserves their relative weights within the block while changing how much attention mass the block receives relative to other blocks.

\subsection{From Output NMSE to Logit Sensitivity}
\label{sec:supp-catr-sensitivity}

Let $z_{ti}^{(h)}$ denote the corrected logit for fitting query $t$, key position $i$, and query head $h$. The set $\mathcal V_t$ contains all causally visible positions across the text and visual pools, including visible BF16 tails. During key regrouping, the cached values, the visibility sets, the output projection, and the BF16 reference output $\mathbf y_t^\star$ are fixed. Evaluating softmax, value aggregation, and the output projection in real arithmetic gives the smooth objective below. Here $D$ is the projected output dimension, and $\varepsilon$ sets a floor on the reference energy.
\begin{equation}
\begin{aligned}
p_{ti}^{(h)}
  &=\frac{\exp z_{ti}^{(h)}}{\sum_{j\in\mathcal V_t}\exp z_{tj}^{(h)}},
    \qquad i\in\mathcal V_t,\\
\mathbf o_t^{(h)}
  &=\sum_{i\in\mathcal V_t}p_{ti}^{(h)}\widehat{\mathbf v}_i^{(h)},\\
\overline{\mathbf y}_t
  &=\sum_h\mathbf W_O^{(h)}\mathbf o_t^{(h)}+\mathbf b_O,\\
E_t
  &=\max\!\left\{\frac{\|\mathbf y_t^\star\|_2^2}{D},\varepsilon\right\},\\
\overline{\mathcal L}(z)
  &=\frac{1}{|\mathcal T|}\sum_{t\in\mathcal T}
    \frac{\|\overline{\mathbf y}_t-\mathbf y_t^\star\|_2^2}{D E_t}.
\end{aligned}
\label{eq:supp-catr-smooth-objective}
\end{equation}

Write $\overline{\mathbf e}_t=\overline{\mathbf y}_t-\mathbf y_t^\star$. Since $E_t$ is fixed, differentiation through the output projection yields $\overline{\mathbf u}_t^{(h)}=2(\mathbf W_O^{(h)})^\top\overline{\mathbf e}_t/(|\mathcal T|D E_t)$. Applying the softmax Jacobian then gives the derivative with respect to a visible corrected logit.
\begin{equation}
\begin{aligned}
\frac{\partial p_{tj}^{(h)}}{\partial z_{ti}^{(h)}}
  &=p_{tj}^{(h)}\bigl(\mathbf 1[j=i]-p_{ti}^{(h)}\bigr),\\
\frac{\partial\mathbf o_t^{(h)}}{\partial z_{ti}^{(h)}}
  &=\sum_{j\in\mathcal V_t}\widehat{\mathbf v}_j^{(h)}
       \frac{\partial p_{tj}^{(h)}}{\partial z_{ti}^{(h)}}\\
  &=p_{ti}^{(h)}\bigl(\widehat{\mathbf v}_i^{(h)}-\mathbf o_t^{(h)}\bigr),\\
\frac{\partial\overline{\mathcal L}}{\partial z_{ti}^{(h)}}
  &=p_{ti}^{(h)}\bigl\langle\overline{\mathbf u}_t^{(h)},
       \widehat{\mathbf v}_i^{(h)}-\mathbf o_t^{(h)}\bigr\rangle .
\end{aligned}
\label{eq:supp-catr-analytic-sensitivity}
\end{equation}

The centered value $\widehat{\mathbf v}_i^{(h)}-\mathbf o_t^{(h)}$ captures the competition induced by softmax. Increasing one logit shifts the head output from its current weighted average toward the corresponding value. The projected residual determines whether that shift brings the output closer to the BF16 reference to first order.

The implementation computes the projected residual through the BF16 forward path and treats casts as identity maps when evaluating the sensitivity. This gives $g$ in Eq.~\eqref{eq:catr-logit-sensitivity} of the main paper, with zero sensitivity at masked positions. Let $z_0$ denote the current corrected logits on the visible entries. A Taylor expansion of the smooth objective about $z_0$ gives
\begin{equation}
\begin{aligned}
&\overline{\mathcal L}(z_0+\Delta z)-\overline{\mathcal L}(z_0)\\
&\quad=\bigl\langle\nabla\overline{\mathcal L}(z_0),\Delta z\bigr\rangle
  +O(\|\Delta z\|_2^2).
\end{aligned}
\label{eq:supp-catr-taylor}
\end{equation}

CATR uses $g$ in place of the analytic gradient and holds it fixed across placement trials within a window. For candidate selection, Eq.~\eqref{eq:catr-risk} of the main paper ranks each key by $\sum_{t,h}|g_{ti}^{(h)}(z_{ti}^{0,(h)}-s_{ti}^{(h)})|$, where $s_{ti}^{(h)}$ is the corresponding BF16 logit. Taking the absolute value before summation prevents strong effects with opposite signs from canceling across queries or heads. The top $m$ keys in each block become candidates. During placement, the products retain their signs so that the cost reflects whether a trial is estimated to increase or decrease the loss.

\subsection{Anchor Baselines and Insertion Costs}
\label{sec:supp-catr-surrogate}

In a fixed window, let $A_b$ be the anchors of block $b$, $\mathcal C$ the union of its blocks' candidate sets, and $I_b(X)$ the candidates assigned to $b$ by assignment $X$. For $j\in B$, write $z_j(B)$ for the vector of finite corrected logits obtained by fitting the key quantizer on $B$, before applying the causal mask. Let $z_j^0$ be the corresponding vector in the current cache. Define $F_j(a)=\sum_{t,h}g_{tj}^{(h)}a_{tj}^{(h)}$, so masked entries contribute zero. The first-order score of the jointly repacked window is
\begin{equation}
\begin{aligned}
B'_b&=A_b\cup I_b(X),\\
S_g(X)&=\sum_{b=1}^{M}\sum_{j\in B'_b}F_j\bigl(z_j(B'_b)-z_j^0\bigr).
\end{aligned}
\label{eq:supp-catr-linear-score}
\end{equation}

The candidate and the anchors have different comparison points. For a candidate, we compare its corrected logit after insertion with its corrected logit in the current cache. For the destination anchors, we compare the fits with and without the inserted candidates. This comparison captures the effect of changing the quantization parameters shared by the destination block. Adding and subtracting the anchor-only logit in each anchor term of \eqref{eq:supp-catr-linear-score} gives the following exact decomposition of $S_g$.
\begin{equation}
\begin{aligned}
\Phi_b(I)
  &=\sum_{i\in I}F_i\bigl(z_i(A_b\cup I)-z_i^0\bigr)\\
  &\quad+\sum_{j\in A_b}F_j\bigl(z_j(A_b\cup I)-z_j(A_b)\bigr),\\
S_g(X)&=C_0+\sum_{b=1}^M\Phi_b(I_b(X)),\\
C_0&=\sum_{b=1}^M\sum_{j\in A_b}F_j\bigl(z_j(A_b)-z_j^0\bigr).
\end{aligned}
\label{eq:supp-catr-anchor-decomposition}
\end{equation}

The anchor sets and their anchor-only fits are fixed during assignment, so $C_0$ is common to every feasible $X$. CATR evaluates each candidate insertion separately and sets $c_{i\to b}=\Phi_b(\{i\})$. Both virtual fits use the same quantization and correction rules as the packed cache. For an anchor present in both fits, the corrected-logit change is the change in the reconstructed query--key dot product divided by $\sqrt d$, minus the change in the Jensen offset.

Summing the single-insertion costs yields an additive assignment objective $J$. When several candidates enter the same block, they can jointly change its shared grid and offset. The interaction term $R_{\mathrm{int}}$ measures the difference between evaluating those candidates together and summing their individual effects.
\begin{equation}
\begin{aligned}
J(X)&=\sum_{b=1}^{M}\sum_{i\in I_b(X)}c_{i\to b},\\
R_{\mathrm{int}}(X)
  &=\sum_{b=1}^{M}\left[\Phi_b(I_b(X))-\sum_{i\in I_b(X)}\Phi_b(\{i\})\right],\\
S_g(X)&=C_0+J(X)+R_{\mathrm{int}}(X).
\end{aligned}
\label{eq:supp-catr-interactions}
\end{equation}

When $m=1$, each block receives one candidate and $R_{\mathrm{int}}$ vanishes. With multiple candidates per block, CATR minimizes $J$ to select the assignment and then refits each changed block using all its assigned keys. Equation~\eqref{eq:supp-catr-interactions} makes explicit which part of the joint first-order score is omitted during the search.

\subsection{Capacity-Constrained Assignment}
\label{sec:supp-catr-assignment}

A window contains $M$ blocks of $G$ keys. Each block contributes $m$ movable candidates and keeps $G-m$ anchors. Let $x_{ib}=1$ indicate that candidate $i$ is assigned to block $b$. Each candidate must be assigned once, and each block must receive exactly $m$ candidates. The resulting problem is
\begin{equation}
\begin{aligned}
\min_X\quad &\sum_{i\in\mathcal C}\sum_{b=1}^{M}c_{i\to b}x_{ib}\\
\text{subject to}\quad
 &\sum_{b=1}^{M}x_{ib}=1 &&(i\in\mathcal C),\\
 &\sum_{i\in\mathcal C}x_{ib}=m &&(1\le b\le M),\\
 &x_{ib}\in\{0,1\}.
\end{aligned}
\label{eq:supp-catr-assignment}
\end{equation}

This is a minimum-cost flow problem. Each candidate supplies one unit of flow, the candidate-to-block edges carry costs $c_{i\to b}$, and each block has capacity $m$. The solver processes candidates in original token order. To add the next candidate, it finds a minimum-cost path to a free slot, allowing previously assigned candidates to move. Moving an assigned candidate $i$ from $b$ to $b'$ incurs an incremental cost of $c_{i\to b'}-c_{i\to b}$.

Suppose that the current assignment is optimal for the first $k$ candidates. Any feasible assignment of those candidates and the next one differs from it by an augmenting path and possibly residual cycles. A negative-cost cycle among the previously assigned candidates would contradict the optimality of the current assignment. The cheapest augmenting path therefore gives an optimal assignment for the first $k+1$ candidates. Starting from the empty assignment and repeating this step minimizes $J$ over all candidates.

Returning every candidate to its original block is feasible. If $X_0$ denotes this assignment, the solver therefore guarantees $J(X^\star)\le J(X_0)$. The actual repacked output can also be affected by the interaction term in \eqref{eq:supp-catr-interactions}, higher-order changes in attention, and finite-precision evaluation. The implementation records the resulting NMSE for diagnostics and applies the assignment without an NMSE improvement test.

\catrrestoreequation
\endgroup

\section{CATR Pseudocode}
\label{sec:supp-catr-pseudocode}

\newcounter{catrsuppalgorithm}
\newcounter{catrsuppalgline}[catrsuppalgorithm]
\newcommand{\catrsuppstep}[2][0]{%
  \stepcounter{catrsuppalgline}%
  \item[\scriptsize\thecatrsuppalgline.]%
  \hspace*{#1em}%
  \parbox[t]{\dimexpr\linewidth-#1em\relax}{\raggedright #2}%
}
\newenvironment{catrsuppalgorithmblock}[4]{%
  \par\smallskip\noindent
  \begin{minipage}{\columnwidth}
  \small\raggedright
  \refstepcounter{catrsuppalgorithm}\label{#1}%
  \hrule\smallskip
  \noindent\textbf{Algorithm~\thecatrsuppalgorithm.\ #2}\par
  \smallskip\hrule\smallskip
  \noindent\hangindent=3.6em\hangafter=1
  \makebox[3.6em][l]{\textbf{Input}}#3\par
  \noindent\hangindent=3.6em\hangafter=1
  \makebox[3.6em][l]{\textbf{Output}}#4\par
  \begin{list}{}{%
    \setlength{\labelwidth}{1.5em}%
    \setlength{\labelsep}{0.5em}%
    \setlength{\leftmargin}{2em}%
    \setlength{\rightmargin}{0pt}%
    \setlength{\topsep}{2pt}%
    \setlength{\partopsep}{0pt}%
    \setlength{\itemsep}{0pt}%
    \setlength{\parsep}{0pt}%
  }%
}{%
  \end{list}\smallskip\hrule
  \end{minipage}\par\smallskip
}

\subsection{Prefix Cache Conversion}

Algorithm~\ref{alg:supp-catr-convert} operates independently in each
attention layer on the $N$ prompt tokens before the final prompt token.
Each modality pool starts with arrival-order key blocks of $G$ tokens.
A search window spans $M$ complete blocks, each of which contributes
$m$ candidates for reassignment. Within each pool, we scan windows
in arrival order. Section~\ref{sec:catr-regrouping} of the main paper uses $G=64$, $M=4$,
and $m=4$.

We retain the last $n=\min(16,N)$ prefill queries in chronological order.
At each window, the fitting queries attend to the current cache over
the full causal context, including visible entries from both modalities,
BF16 tails, and blocks updated in earlier windows.

The window sensitivities $g$ and candidate risks $r$ follow Eqs.~\ref{eq:catr-logit-sensitivity} and~\ref{eq:catr-risk} of the main paper. Every trial in a window uses the same
sensitivities. The cost weights the candidate's corrected-logit
shift relative to the current cache and the anchors' shifts relative
to their anchor-only fit. The assignment is shared across KV heads.
It assigns each candidate once, fills $m$ slots per block, and allows
candidates to return to their original blocks.

Complete key blocks outside the searched windows retain their
arrival-order membership. Incomplete tails remain in BF16. Values are
packed in arrival order with fixed quantization grids during regrouping.
The value channel-group size governs scale sharing within a token.
The packing length specifies how many value tokens are stored together.
Both caches retain the original token indices for causal masking and
key--value pairing.

\subsection{Jensen-Corrected Decoding}

Decoding begins with the final prompt token and reuses the regrouped
prefix. In Algorithm~\ref{alg:supp-catr-decode}, $B(i)$ denotes the
physical block of the quantized key at original position $i$. Query
heads sharing a KV head read the same entries. Each head $h$ uses its
own query to compute the second-order Jensen offset
$\beta^{(h)}_{t,B(i)}$ from Eq.~\ref{eq:catr-corrected-logits} of the main paper.

\begin{catrsuppalgorithmblock}{alg:supp-catr-convert}{Prefix cache conversion}
  {BF16 prefix $K,V$, the $n$ sampled prefill queries, original token
   indices and modalities, output projection $\mathbf{W}_O$, and $G,M,m$}
  {Converted key and value caches}
\catrsuppstep{Initialize the text and visual caches in arrival order}
\catrsuppstep{Quantize full blocks and keep incomplete tails in BF16}
\catrsuppstep{\textbf{if} $n<4$ or neither pool has a complete window,
              \textbf{return} the initialized caches}
\catrsuppstep{Set $u\gets\lfloor n/4\rfloor$ and use the first $n-2u$ queries
              as the fitting set $\mathcal{T}$}
\catrsuppstep{Reserve the next two groups of $u$ queries for diagnostics}
\catrsuppstep{Compute BF16 reference outputs for all $n$ queries
              from the original prefix}
\catrsuppstep{\textbf{for} each complete window, text before visual, \textbf{do}}
  \catrsuppstep[1]{Evaluate corrected attention for $\mathcal{T}$ on the current cache}
  \catrsuppstep[1]{Compute the sensitivities $g$ and risks $r$}
  \catrsuppstep[1]{In each current block $B_b^0$, select the $m$
                   highest-risk keys as $C_b$, breaking ties by original index}
  \catrsuppstep[1]{Set $A_b\gets B_b^0\setminus C_b$ for each $b$
                   and $\mathcal{C}\gets\bigcup_b C_b$}
  \catrsuppstep[1]{\textbf{for} each destination block $b$ \textbf{do}}
    \catrsuppstep[2]{Fit on $A_b$ and compute the Jensen offsets}
    \catrsuppstep[2]{\textbf{for} each candidate $i\in\mathcal{C}$ \textbf{do}}
      \catrsuppstep[3]{Fit on $A_b\cup\{i\}$ and recompute the Jensen offsets}
      \catrsuppstep[3]{$c_{i\to b}\gets\Phi_b(\{i\})$ via
                       \eqref{eq:supp-catr-anchor-decomposition}}
    \catrsuppstep[2]{\textbf{end for}}
  \catrsuppstep[1]{\textbf{end for}}
  \catrsuppstep[1]{Solve \eqref{eq:supp-catr-assignment} for $X^\star$}
  \catrsuppstep[1]{Apply $X^\star$ and re-encode each changed block in the
                   cache by fitting on all $G$ assigned keys}
  \catrsuppstep[1]{Record post-update NMSE on the diagnostic queries}
\catrsuppstep{\textbf{end for}}
\catrsuppstep{\textbf{return} regrouped $K$ and arrival-order $V$ caches}
\end{catrsuppalgorithmblock}

\begin{catrsuppalgorithmblock}{alg:supp-catr-decode}{Jensen-corrected decode step}
  {Query, key, and value states $q_t,k_t,v_t$ at original position $t$,
   the layer cache, and output projection $\mathbf{W}_O$}
  {Projected attention output and updated layer cache}
\catrsuppstep{Append $k_t,v_t$ to the text buffers with index $t$}
\catrsuppstep{Quantize newly completed blocks in arrival order}
\catrsuppstep{\textbf{for} each query head $h$ \textbf{do}}
  \catrsuppstep[1]{Compute scaled logits at causally visible positions}
  \catrsuppstep[1]{Subtract the offset in \eqref{eq:supp-catr-jensen}
                   for quantized keys and use zero for BF16 keys}
  \catrsuppstep[1]{Apply one softmax over visible positions in both pools}
  \catrsuppstep[1]{Aggregate values by original token index}
\catrsuppstep{\textbf{end for}}
\catrsuppstep{Apply $\mathbf{W}_O$ to the combined head outputs}
\catrsuppstep{\textbf{return} the projected output and updated layer cache}
\end{catrsuppalgorithmblock}

\clearpage

\begin{table*}[tp]
    \centering
    \caption{Comparison under method-specific configurations.
    Bold and underlining mark the best and second-best results among quantized methods.
    BF16 and CATR rows are shaded gray and blue, with CATR's effective KV bitwidth in red.}
    \label{tab:supp-catr-method-specific}
    \footnotesize
    \setlength{\tabcolsep}{4pt}
    \renewcommand{\arraystretch}{1.0}
    \renewcommand{\multirowsetup}{\centering}
    \begin{tabular}{ccccccccc}
        \toprule
        Model & Method & AI2D$\uparrow$ & DocVQA$\uparrow$ & MMStar$\uparrow$ &
        OCRBench$\uparrow$ & ScienceQA$\uparrow$ & Avg$\uparrow$ & Effective Bitwidth$\downarrow$ \\
        \midrule
        \rowcolor{bfgray}
        \cellcolor{white}\multirow{6}{*}{Qwen3-VL-2B-Instruct} & BF16 & 76.52 & 91.81 & 55.20 & 84.60 & 87.75 & 79.18 & 16.00 \\
        & KIVI & 70.92 & \underline{90.80} & 52.67 & 81.90 & 82.50 & 75.76 & 4.20 \\
        & DKVQ & \textbf{74.71} & 89.95 & 53.40 & \underline{82.20} & 83.24 & \underline{76.70} & 3.89 \\
        & OScaR & 70.34 & 90.38 & \underline{53.60} & 81.70 & \underline{85.47} & 76.30 & 4.41 \\
        & AKVQ-VL & 71.44 & 88.91 & 52.93 & 81.00 & 83.79 & 75.61 & \underline{3.88} \\
        \rowcolor{oursblue}
        \cellcolor{white} & \textbf{CATR (Ours)} & \underline{72.18} & \textbf{91.00} & \textbf{55.08} & \textbf{83.50} & \textbf{86.42} & \textbf{77.64} & \textcolor{red}{\textbf{3.31}} \\
        \midrule
        \rowcolor{bfgray}
        \cellcolor{white}\multirow{6}{*}{Qwen3-VL-4B-Instruct} & BF16 & 82.35 & 94.70 & 62.40 & 87.50 & 93.26 & 84.04 & 16.00 \\
        & KIVI & \textbf{81.99} & 94.12 & 60.87 & 85.90 & 92.46 & 83.07 & 4.20 \\
        & DKVQ & 81.83 & 93.45 & 61.00 & 85.40 & 92.22 & 82.78 & 3.89 \\
        & OScaR & \underline{81.87} & \underline{94.25} & 62.40 & \textbf{87.00} & \underline{92.96} & \textbf{83.70} & 4.41 \\
        & AKVQ-VL & 81.70 & 93.97 & \underline{62.67} & 85.50 & 92.56 & 83.28 & \underline{3.85} \\
        \rowcolor{oursblue}
        \cellcolor{white} & \textbf{CATR (Ours)} & 81.77 & \textbf{94.59} & \textbf{62.93} & \underline{86.10} & \textbf{93.01} & \underline{83.68} & \textcolor{red}{\textbf{3.31}} \\
        \midrule
        \rowcolor{bfgray}
        \cellcolor{white}\multirow{6}{*}{Qwen3-VL-8B-Instruct}
        & BF16 & 83.97 & 95.13 & 64.73 & 87.70 & 94.30 & 85.17 & 16.00 \\

        & KIVI & 83.65 & 94.88 & 63.20
        & \underline{86.90} & \underline{94.35}
        & 84.59 & \underline{3.74} \\

        & DKVQ & \underline{83.81} & 94.94 & 63.73
        & 86.00 & \textbf{94.50}
        & 84.60 & 3.89 \\

        & OScaR & 83.74 & \textbf{95.36} & 63.73
        & 86.20 & 94.05
        & \underline{84.62} & 3.97 \\

        & AKVQ-VL & \textbf{83.84} & 94.87 & \underline{64.13}
        & 85.90 & 94.15
        & 84.58 & 3.87 \\

        \rowcolor{oursblue}
        \cellcolor{white}
        & \textbf{CATR (Ours)}
        & 83.65 & \underline{95.09} & \textbf{64.60}
        & \textbf{87.20} & 93.55
        & \textbf{84.82} & \textcolor{red}{\textbf{3.31}} \\
        \midrule
        \rowcolor{bfgray}
        \cellcolor{white}\multirow{6}{*}{InternVL3.5-4B} & BF16 & 80.57 & 91.48 & 64.78 & 83.40 & 96.48 & 83.34 & 16.00 \\
        & KIVI & 80.08 & \underline{90.57} & 62.53 & 80.50 & \underline{97.47} & 82.23 & 3.52 \\
        & DKVQ & 80.12 & 90.19 & \textbf{62.93} & \underline{81.40} & 97.37 & \underline{82.40} & 3.40 \\
        & OScaR & 80.15 & \textbf{90.78} & \textbf{62.93} & \textbf{81.70} & \textbf{97.52} & \textbf{82.62} & 3.44 \\
        & AKVQ-VL & \textbf{80.38} & 90.08 & 62.13 & 80.10 & 97.32 & 82.00 & \underline{3.37} \\
        \rowcolor{oursblue}
        \cellcolor{white} & \textbf{CATR (Ours)} & \underline{80.34} & 90.22 & \underline{62.60} & 80.00 & 97.22 & 82.08 & \textcolor{red}{\textbf{2.66}} \\
        \midrule
        \rowcolor{bfgray}
        \cellcolor{white}\multirow{6}{*}{Molmo-7B-O} & BF16 & 74.68 & 66.13 & 46.37 & 67.00 & 92.36 & 69.31 & 16.00 \\
        & KIVI
            & \underline{74.35} & \underline{66.08} & 45.78
            & \textbf{67.20} & 92.02 & \underline{69.09} & \underline{3.98} \\
        & DKVQ
            & \textbf{74.48} & \textbf{67.20} & 46.06
            & 65.50 & 91.18 & 68.88 & 5.74 \\
        & OScaR
            & 74.22 & 65.69 & 46.24
            & \underline{66.20} & 92.56 & 68.98 & 4.87 \\
        & AKVQ-VL
            & 74.00 & 65.28 & \textbf{47.78}
            & 65.90 & \textbf{92.81} & \textbf{69.15} & 4.00 \\
        \rowcolor{oursblue}
        \cellcolor{white} & \textbf{CATR (Ours)} & 74.06 & 65.66 & \underline{47.56} & 65.50 & \underline{92.66} & \underline{69.09} & \textcolor{red}{\textbf{2.94}} \\
        \bottomrule
    \end{tabular}
\end{table*}

\section{Generalization Across Model Families and Scales}
\label{sec:supp-catr-generalization}

We extend the Qwen3-VL comparison to 8B parameters to assess generalization
within a model family.
We also add Molmo-7B-O, extending the evaluation to a third family alongside
Qwen3-VL and InternVL3.5.
The method-specific comparison covers five models from 2B to 8B parameters.
The matched INT2 comparison covers four models from 2B to 7B parameters,
including Molmo-7B-O.

For each Molmo-7B-O comparison, all methods are evaluated on the same
12,954 examples, and MMStar scores are macro-averaged over 18 categories.
Avg is the unweighted mean of the five benchmark scores on a 0--100 scale.

\subsection{Accuracy and Storage under Method-Specific Configurations}
Table~\ref{tab:supp-catr-method-specific} shows that CATR achieves the lowest
effective KV bitwidth on all five models while achieving average scores
comparable to or higher than those of the strongest quantized baselines.
CATR uses prefill queries to guide key regrouping within fixed-capacity
visual and textual blocks. By choosing which keys share a quantization
scale based on their effect on the attention output after Jensen correction,
CATR preserves downstream accuracy with a compact KV cache.

On Qwen3-VL-8B-Instruct, CATR achieves the highest average score
among the quantized methods at 84.82, compared with 84.62 for
OScaR and 84.59 for KIVI.
CATR uses 3.31 effective KV bits per scalar, reducing KV-cache
storage by 11.5\% relative to KIVI at 3.74 bits.
On Molmo-7B-O, CATR scores 69.09\% and uses approximately 39.6\% fewer
effective KV bits per scalar than OScaR, which scores 68.98\%.
These results validate that CATR's accuracy--storage trade-off generalizes
across the evaluated model families and parameter scales.

\subsection{Comparison at Nominal INT2 Precision}

Table~\ref{tab:supp-catr-matched} compares methods using
INT2 quantized K/V payloads.
Total persistent cache storage additionally depends on
quantization metadata, retained high-precision entries,
and method-specific auxiliary state.
This comparison therefore matches nominal payload precision;
byte-identical total cache footprints have not been verified.

Under this setting, CATR achieves the highest average score
among quantized methods for every evaluated model.
CATR determines which keys share quantization scales by
estimating the attention-layer output error after Jensen
correction. Its assignment cost accounts for how changes
to the shared scales affect both the candidate key and
the keys already in the destination block.

CATR improves the average score by up to 2.59\% relative
to the strongest quantized baseline.
On Molmo-7B-O, CATR achieves 69.30\%, compared with
69.26\% for KIVI and 69.31\% for BF16, approaching the
unquantized reference.
These results show favorable benchmark performance across
the evaluated model families and parameter scales under
nominal INT2 quantization.

\begin{table*}[tp]
    \centering
    \caption{Comparison under a matched INT2 configuration.
    BF16 serves as the full-precision reference.
    Bold and underlining mark the best and second-best scores among quantized methods.}
    \label{tab:supp-catr-matched}
    \footnotesize
    \setlength{\tabcolsep}{4pt}
    \renewcommand{\arraystretch}{1.0}
    \renewcommand{\multirowsetup}{\centering}
    \begin{tabular}{ccccccccc}
        \toprule
        Model & Method & KV Format & AI2D$\uparrow$ & DocVQA$\uparrow$ &
        MMStar$\uparrow$ & OCRBench$\uparrow$ & ScienceQA$\uparrow$ & Avg$\uparrow$ \\
        \midrule
        \rowcolor{bfgray}
        \cellcolor{white}\multirow{6}{*}{Qwen3-VL-2B-Instruct} & BF16 & BF16 & 76.52 & 91.81 & 55.20 & 84.60 & 87.75 & 79.18 \\
        & KIVI & INT2 & 70.08 & \textbf{90.93} & \underline{52.40} & \textbf{83.80} & 81.76 & \underline{75.79} \\
        & DKVQ & INT2 & \underline{71.92} & 89.82 & 51.40 & 81.60 & 80.71 & 75.09 \\
        & OScaR & INT2 & 67.10 & \underline{90.56} & 51.53 & 78.20 & \underline{84.58} & 74.39 \\
        & AKVQ-VL & INT2 & 70.79 & 89.38 & 52.20 & 75.20 & 84.09 & 74.33 \\
        \rowcolor{oursblue}
        \cellcolor{white} & \textbf{CATR (Ours)} & INT2 & \textbf{74.22} & 90.21 & \textbf{55.00} & \underline{82.40} & \textbf{86.91} & \textbf{77.75} \\
        \midrule
        \rowcolor{bfgray}
        \cellcolor{white}\multirow{6}{*}{Qwen3-VL-4B-Instruct} & BF16 & BF16 & 82.35 & 94.70 & 62.40 & 87.50 & 93.26 & 84.04 \\
        & KIVI & INT2 & \underline{81.74} & 94.20 & 60.60 & \textbf{86.10} & 92.56 & \underline{83.04} \\
        & DKVQ & INT2 & 80.80 & 93.58 & 59.00 & \underline{85.80} & 91.42 & 82.12 \\
        & OScaR & INT2 & 81.61 & \underline{94.33} & 61.33 & 84.90 & \underline{93.01} & \underline{83.04} \\
        & AKVQ-VL & INT2 & 81.67 & 94.12 & \underline{61.60} & 84.10 & 92.86 & 82.87 \\
        \rowcolor{oursblue}
        \cellcolor{white} & \textbf{CATR (Ours)} & INT2 & \textbf{82.22} & \textbf{94.37} & \textbf{62.80} & 85.00 & \textbf{93.26} & \textbf{83.53} \\
        \midrule
        \rowcolor{bfgray}
        \cellcolor{white}\multirow{6}{*}{InternVL3.5-4B} & BF16 & BF16 & 80.57 & 91.48 & 64.78 & 83.40 & 96.48 & 83.34 \\
        & KIVI & INT2 & 80.08 & 90.85 & 64.01 & \underline{82.10} & \textbf{96.53} & 82.71 \\
        & DKVQ & INT2 & \textbf{80.57} & 90.27 & 63.03 & \textbf{82.20} & 96.28 & 82.47 \\
        & OScaR & INT2 & \textbf{80.57} & 90.90 & \textbf{65.37} & 81.70 & 96.38 & \underline{82.98} \\
        & AKVQ-VL & INT2 & 80.38 & \underline{90.93} & 64.61 & 82.00 & 96.33 & 82.85 \\
        \rowcolor{oursblue}
        \cellcolor{white} & \textbf{CATR (Ours)} & INT2 & \underline{80.51} & \textbf{91.03} & \underline{65.07} & \textbf{82.20} & \underline{96.43} & \textbf{83.05} \\
        \midrule
        \rowcolor{bfgray}
        \cellcolor{white}\multirow{6}{*}{Molmo-7B-O} & BF16 & BF16 & 74.68 & 66.13 & 46.37 & 67.00 & 92.36 & 69.31 \\
        & KIVI & INT2 & 74.16 & \underline{66.17} & 47.48 & \textbf{66.80} & 91.67 & \underline{69.26} \\
        & DKVQ & INT2 & 73.83 & \textbf{66.94} & 46.44 & 65.70 & 90.18 & 68.62 \\
        & OScaR & INT2 & \textbf{74.61} & 65.63 & 46.44 & \textbf{66.80} & \underline{92.22} & 69.14 \\
        & AKVQ-VL & INT2 & 73.93 & 65.28 & \textbf{48.30} & \underline{66.50} & 92.02 & 69.21 \\
        \rowcolor{oursblue}
        \cellcolor{white} & \textbf{CATR (Ours)} & INT2 & \underline{74.38} & 65.38 & \underline{48.21} & 65.90 & \textbf{92.61} & \textbf{69.30} \\
        \bottomrule
    \end{tabular}
\end{table*}

\subsection{Correction-Aware Regrouping}
CATR uses the current input's prefill queries to score candidate key
placements by their estimated effect on the attention-layer output error
after Jensen correction.
Each placement can change the scales shared by a block, so the score
accounts for the resulting effects on the candidate and the existing keys
in its destination block.
CATR uses these scores to assign keys to fixed-capacity blocks within
each modality.
On Qwen3-VL-2B-Instruct, the ablations in Sec.~\ref{sec:ablation} of the main paper show
that this design lowers corrected attention-output error under a common
cache layout and that both scoring components contribute to benchmark
accuracy.
The expanded comparisons validate CATR's design across three model
families and the evaluated parameter scales, showing that grouping keys
according to their effect on corrected attention outputs can preserve
downstream accuracy in low-bit KV caches.

\subsection{Token Regrouping Across Model Sizes}
\label{sec:supp-regrouping-model-sizes}

We extend the token regrouping comparison in the main paper to
Qwen3-VL-4B-Instruct and include the Qwen3-VL-2B-Instruct results for
comparison. Within each model, all four strategies use the same
quantization format and block capacity. Arrival preserves the original
token order, and Random regroups keys at random within 256-token windows.
K-MSE and CATR use the same selection of four movable keys per 64-token
block. K-MSE scores placements by key reconstruction error. CATR uses
a first-order estimate of the attention-layer output error after Jensen
correction and accounts for the effects on existing keys that share the
destination block's quantization parameters.

\begin{table*}[t]
    \centering
    \caption{Comparison of token regrouping strategies at two model sizes.
    Jensen-corrected output NMSE is evaluated on held-out diagnostic queries.}
    \label{tab:supp-regrouping-model-sizes}
    \footnotesize
    \setlength{\tabcolsep}{7pt}
    \renewcommand{\arraystretch}{1.1}
    \begin{tabular}{lcccccccc}
        \toprule
        \multirow{3}{*}{Method}
        & \multicolumn{4}{c}{Qwen3-VL-2B-Instruct}
        & \multicolumn{4}{c}{Qwen3-VL-4B-Instruct} \\
        \cmidrule(lr){2-5}\cmidrule(lr){6-9}
        & \multicolumn{2}{c}{Corrected Output NMSE$\downarrow$}
        & \multicolumn{2}{c}{Benchmark Score$\uparrow$}
        & \multicolumn{2}{c}{Corrected Output NMSE$\downarrow$}
        & \multicolumn{2}{c}{Benchmark Score$\uparrow$} \\
        \cmidrule(lr){2-3}\cmidrule(lr){4-5}
        \cmidrule(lr){6-7}\cmidrule(lr){8-9}
        & AI2D & MMStar & AI2D & MMStar
        & AI2D & MMStar & AI2D & MMStar \\
        \midrule
        Arrival & 0.2736 & 0.3100 & 71.66 & 54.30
                & 0.2213 & 0.2396 & 81.48 & 62.67 \\
        Random  & 0.2739 & 0.3109 & 72.05 & 54.27
                & 0.2258 & 0.2450 & 81.35 & 62.53 \\
        K-MSE   & 0.2738 & 0.3102 & 72.09 & 54.49
                & 0.2228 & 0.2420 & 81.51 & 62.87\\
        \midrule
        \rowcolor{oursblue}
        \textbf{CATR}
        & \textbf{0.2730} & \textbf{0.3095} & \textbf{72.18} & \textbf{55.08}
        & \textbf{0.2168} & \textbf{0.2343} & \textbf{81.77} & \textbf{62.93} \\
        \bottomrule
    \end{tabular}
\end{table*}

Table~\ref{tab:supp-regrouping-model-sizes} shows that CATR achieves the
lowest corrected output NMSE on AI2D and MMStar at both model sizes.
On Qwen3-VL-4B-Instruct, CATR lowers NMSE relative to Arrival by 2.0\%
on AI2D and 2.2\% on MMStar. CATR also achieves the highest scores on both
benchmarks at 2B and the highest MMStar score at 4B, improving it from
62.67 to 62.93 relative to Arrival. The 4B AI2D scores are close across
the four strategies.

K-MSE yields higher corrected output NMSE than Arrival on both benchmarks
at both model sizes. The results support choosing which keys share
quantization parameters by their effect on the attention output after
Jensen correction. The consistent NMSE reductions and MMStar gains show
that CATR's correction-aware regrouping remains effective from 2B to 4B
within the Qwen3-VL family.

\Needspace{10\baselineskip}
\subsection{Number of Movable Keys per Block}
\label{sec:supp-movable-key-count}

On Qwen3-VL-2B-Instruct, we select 2, 4, or 8 keys per 64-token
block as candidates for regrouping within a fixed 256-token search
window. We evaluate all three settings on the same 2,017 ScienceQA
image questions and 1,500 MMStar questions, keeping the KV cache
format and decoding settings fixed within each benchmark
(Table~\ref{tab:supp-movable-key-count}).

\begin{table*}[t]
    \centering
    \caption{Effect of the number of movable keys per block on
    ScienceQA accuracy and MMStar macro accuracy. MMStar scores
    are averaged across 18 categories. Bold indicates the highest
    CATR score in each column.}
    \label{tab:supp-movable-key-count}
    \footnotesize
    \setlength{\tabcolsep}{6pt}
    \renewcommand{\arraystretch}{1.08}
    \begin{tabular}{@{}lcc@{}}
        \toprule
        Setting & ScienceQA (\%)$\uparrow$ & MMStar (\%)$\uparrow$ \\
        \midrule
        \rowcolor{bfgray}
        BF16     & 87.75 & 55.20 \\
        \midrule
        CATR (2) & 86.07 & 54.97 \\
        \rowcolor{oursblue}
        CATR (4) & \textbf{86.42} & \textbf{55.08} \\
        CATR (8) & 85.97 & 54.97 \\
        \bottomrule
    \end{tabular}
\end{table*}

On ScienceQA, using four movable keys per block yields 86.42\% accuracy,
with absolute gains of 0.35\% and 0.45\% over the settings with two and
eight keys, respectively. The same configuration also leads on MMStar
with 55.08\% macro accuracy, an absolute gain of approximately 0.11\%
over each alternative.
\clearpage

\section{Visualizing Post-Correction Attention Output Error}
\label{sec:supp-output-error}

We compare arrival-order key blocks and CATR using the same INT2
format, value cache, and Jensen correction rule. In each key block,
tokens share a quantization step size for each key channel. Changing
block membership therefore changes the quantization grid used to
reconstruct the keys in that block. The new step sizes also change
the Jensen offset, which depends on the query and the squared step
sizes of the block.

For a given query head and query position, the same offset is
subtracted from all quantized-key logits in a block. This subtraction
preserves the relative logits of the reconstructed keys within the
block and can change the attention mass assigned to the block.
Regrouping can affect both quantities. It changes the individual
reconstructed logits through the new quantization grid and changes
the block-wide offset applied to those logits. After softmax, these
changes determine how the same cached values contribute to the
projected attention output. CATR thus scores a candidate placement
using its estimated effect on the corrected output, accounting for
changes to the candidate and to the other keys that share its
destination grid.

For query $t$ and output channel $c$, we visualize the absolute error
normalized by the RMS of the BF16 reference output,
\[
e_{t,c}
=
\frac{\left|\widehat{y}_{t,c}-y^\star_{t,c}\right|}
     {\operatorname{RMS}(\mathbf{y}^\star_t)}.
\]
Here $\widehat{\mathbf{y}}_t$ is the projected attention-layer output
after Jensen correction, and $\mathbf{y}^\star_t$ is the corresponding
BF16 reference.

\begin{figure}[!t]
    \centering
    \includegraphics[width=\columnwidth]{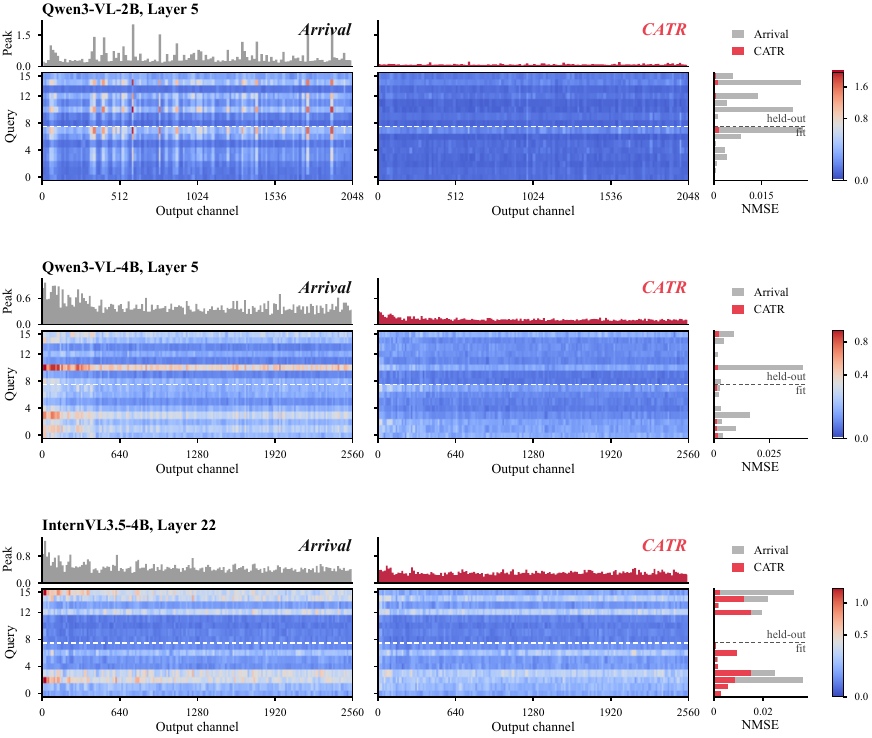}
    \caption{\textbf{Post-correction output error across channels and queries.}
    Each row compares Arrival with CATR for one model and layer using
    a shared color scale. The profiles above the heatmaps show peak
    error by output channel, and the bars on the right show per-query
    NMSE. The dashed line separates fitting queries from held-out
    diagnostic queries.}
    \label{fig:supp-error-heatmaps}
\end{figure}

Figure~\ref{fig:supp-error-heatmaps} shows where this error concentrates.
Vertical streaks identify output channels with high error across
multiple queries, and horizontal bands identify queries whose errors
extend across many channels. The peak profiles localize the largest
channel-wise errors, and the per-query NMSE bars summarize the
residual across all output channels. The held-out queries come from
the same prefill sequence and are reserved for evaluating the fitted
grouping. In the examples shown, CATR attenuates prominent streaks and
bands, with improvements visible on both fitting and held-out queries.

\begin{figure}[!t]
    \centering
    \includegraphics[width=\columnwidth]{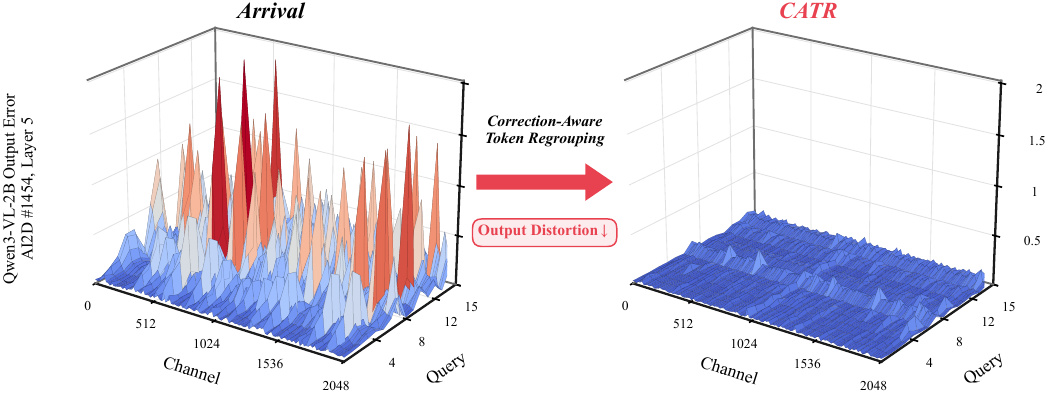}\par\smallskip
    \includegraphics[width=\columnwidth]{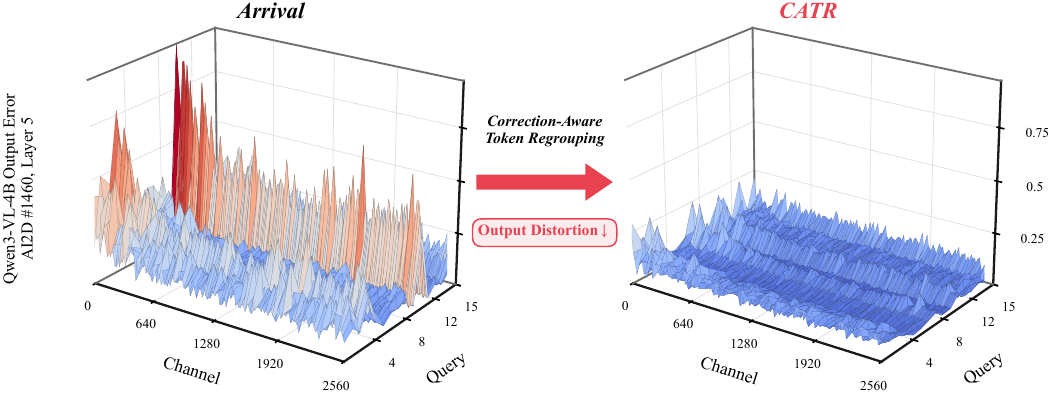}\par\smallskip
    \includegraphics[width=\columnwidth]{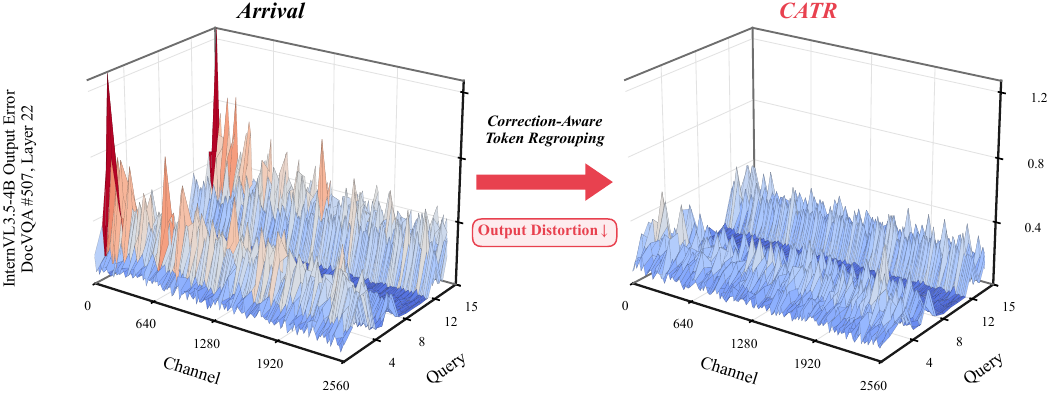}
    \caption{\textbf{Surface views of post-correction output error.}
    The rows show Qwen3-VL-2B, Qwen3-VL-4B, and InternVL3.5-4B from
    top to bottom. Surface height represents the normalized absolute
    error $e_{t,c}$ for each query and output channel. Arrival is on
    the left and CATR is on the right, with a common vertical scale
    within each pair.}
    \label{fig:supp-error-surfaces}
\end{figure}

The paired surfaces in Fig.~\ref{fig:supp-error-surfaces} make the
height and extent of the largest error peaks easier to see. The
prominent peaks under arrival-order grouping become lower after
regrouping, and some query-dependent error remains visible. These
views complement the aggregate NMSE in Table~\ref{tab:regrouping} of the main paper by
showing which queries and output channels contribute to the change.

\clearpage
\section{Qualitative Examples}
\label{sec:supp-qualitative}

Figures~\ref{fig:supp-qual-1}--\ref{fig:supp-qual-3} show five selected
examples from the runs summarized in Table~\ref{tab:main_method_specific} of the main paper. All
methods receive the same image and prompt and use greedy decoding.
We reproduce the evaluation outputs, group identical responses where
appropriate, and mark omissions with ellipses.

In Example~1, the answer requires counting six top-level entries
among subentries and subtotals. The quantized baselines return counts
of four or five. Example~2 requires binding row~13 to its label.
KIVI combines text from rows~13 and~14, and the other three baselines
return the label from row~14. CATR matches the correct BF16 answers
in both cases. The same need to identify the requested relationship
arises in Example~4. All four baselines choose a decrease in snakes,
which the diagram links to mice as prey. CATR and BF16 choose an
increase in plants, following the feeding relationship shown for
the rabbit.

In Example~3, DKVQ identifies the denominator of $50\%$ and AKVQ-VL
identifies the numerator of $16\%$. All four baselines reach the
128-token limit while explaining their reasoning, before giving the
ratio. CATR returns the exact ratio of $0.32$ directly, as requested.
BF16 gives the numerically inexact value of $0.325$. Example~5
requires selecting the bars for grades~8 through~10 before taking
their mean. CATR explicitly uses $26\%$, $31\%$, and $34\%$ and
reports the rounded mean of $30.33\%$. BF16 and the four quantized
baselines report $28.33\%$.

The table, chart, and diagram examples depend on selecting specific
evidence from the cached prompt. Changing which keys share a block
can change both their reconstruction and the block's Jensen offset.
These changes affect how attention weights the cached values for a
given query. CATR therefore uses prefill queries from the current
input to score candidate key exchanges by the estimated change in
projected attention-output error relative to BF16 after Jensen
correction. Each score accounts for how refitting the destination
block affects both the moved key and the keys already in that block.
Reducing this distortion can help preserve distinctions among nearby
rows, bars, and diagram links.

Table~\ref{tab:regrouping} tests this explanation with the quantization format and block
capacity held fixed. CATR achieves lower corrected-output NMSE on
held-out queries than arrival-order and K-MSE grouping on both
benchmarks. Table~\ref{tab:scoring_ablation} shows that using uncorrected logits for scoring
or omitting the effects on existing block members lowers both
benchmark scores, with Jensen correction applied during evaluation
in all variants.

\definecolor{qualframe}{RGB}{31,89,153}
\definecolor{qualback}{RGB}{243,247,252}
\newtcolorbox{qualbox}[1]{enhanced, colback=qualback, colframe=qualframe, arc=1.5mm, boxrule=0.8pt,
  left=2mm, right=2mm, top=1mm, bottom=1mm, fonttitle=\small, coltitle=white, title={#1}}
\newcommand{\qualsep}{\par\vspace{2pt}\noindent\tikz\draw[dashed, qualframe!60] (0,0)--(\linewidth,0);\par\vspace{2pt}}
\newcommand{\qok}{\textcolor{green!50!black}{\ding{51}}}
\newcommand{\qno}{\textcolor{red}{\ding{55}}}
\newcommand{\errtype}[1]{\textcolor{red}{Error type: #1.}}
\newcommand{\qcut}{\textcolor{gray}{[cut at the 128-token limit]}}

\begin{figure*}[t]
\small
\begin{qualbox}{Example 1. \textbf{Qwen3-VL-2B-Instruct}, DocVQA (table counting)}
\begin{minipage}[c]{0.52\linewidth}\centering
  \includegraphics[width=\linewidth]{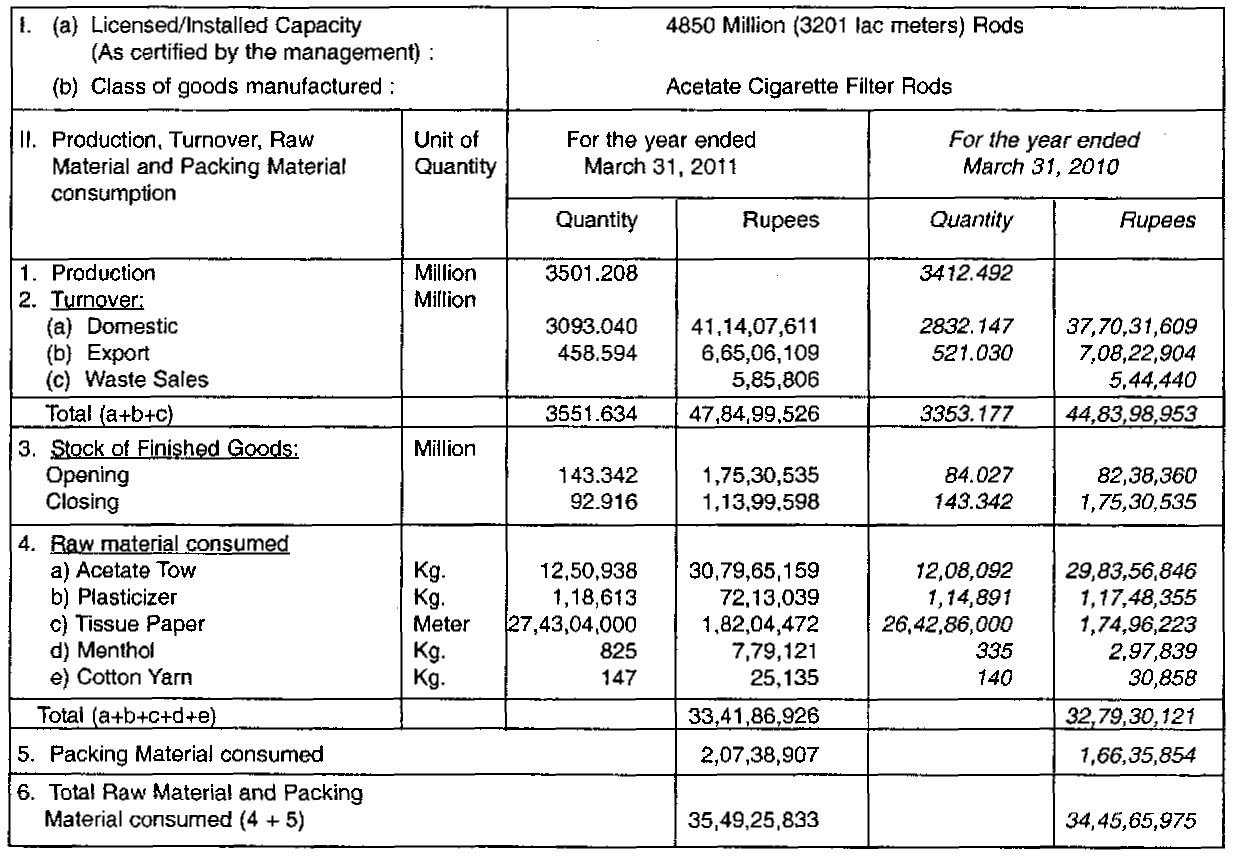}
\end{minipage}\hfill
\begin{minipage}[c]{0.45\linewidth}
\textbf{Question:} How many points are there in section II of the second table? \quad (Ground truth: 6)
\qualsep
\textbf{BF16 Response:} 6 \qok
\qualsep
\textbf{KIVI Response:} 5 \qno \qquad \textbf{DKVQ Response:} 5 \qno\\
\textbf{OScaR Response:} 4 \qno \qquad \textbf{AKVQ-VL Response:} 5 \qno\\
\errtype{Miscount of the numbered items}
\qualsep
\textbf{CATR (Ours) Response:} 6 \qok
\end{minipage}
\end{qualbox}

\vspace{4pt}
\begin{qualbox}{Example 2. \textbf{Qwen3-VL-2B-Instruct}, DocVQA (table lookup)}
\centering
\includegraphics[width=0.92\linewidth]{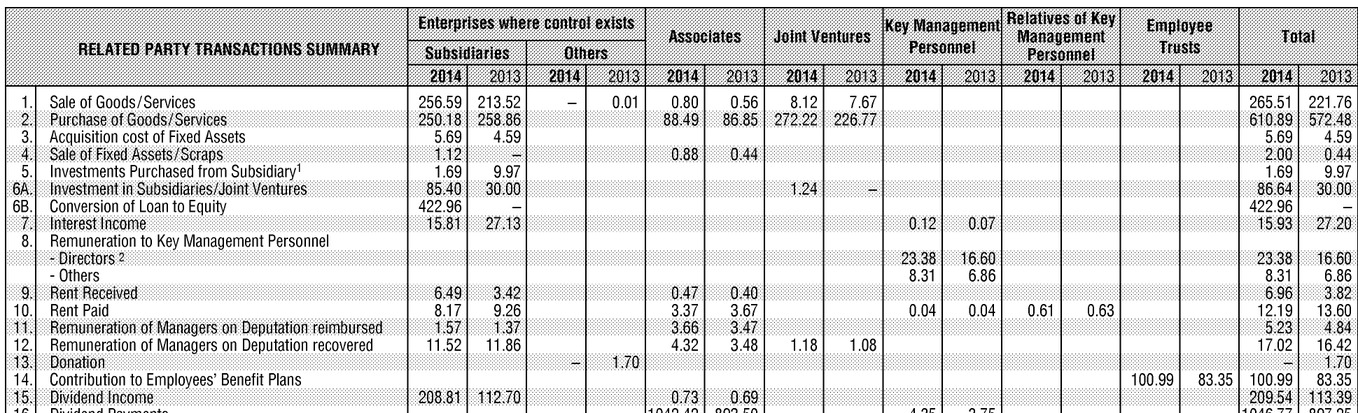}
\par\raggedright
\qualsep
\textbf{Question:} What is the `Related Party Transactions Summary' numbered 13? \quad (Ground truth: Donation)
\qualsep
\textbf{BF16 Response:} Donation \qok
\qualsep
\textbf{KIVI Response:} Donation to Employees' Benefit Plans \qno\quad \errtype{Merges rows 13 and 14}\\
\textbf{DKVQ Response:} 14. Contribution to Employees' Benefit Plans \qno\\
\textbf{OScaR / AKVQ-VL Response:} Contribution to Employees' Benefit Plans \qno\quad \errtype{Reads row 14 instead of row 13}
\qualsep
\textbf{CATR (Ours) Response:} Donation \qok
\end{qualbox}
\caption{\textbf{Qualitative examples on Qwen3-VL-2B, DocVQA.} The image (cropped to the region holding the answer) and the question are
identical for all methods; responses are copied from the Table~\ref{tab:main_method_specific} runs, with identical responses grouped.
In both cases, all four quantized baselines answer incorrectly while CATR keeps the BF16 answer.}
\label{fig:supp-qual-1}
\end{figure*}

\begin{figure*}[t]
\small
\begin{qualbox}{Example 3. \textbf{Qwen3-VL-2B-Instruct}, OCRBench (chart question answering)}
\begin{minipage}[t]{0.22\linewidth}\vspace{0pt}\centering
  \includegraphics[width=\linewidth]{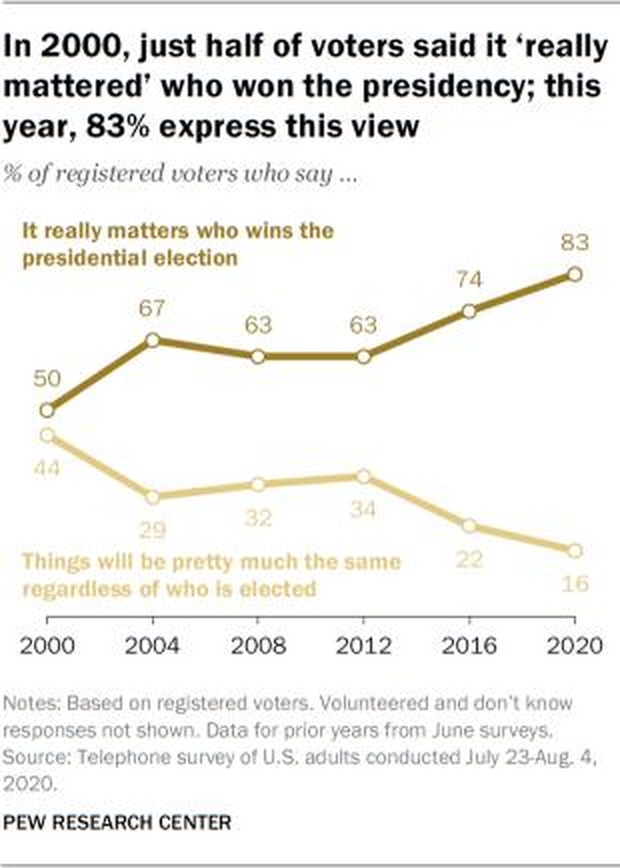}
\end{minipage}\hfill
\begin{minipage}[t]{0.75\linewidth}\vspace{0pt}
\textbf{Question:} What's the ratio of least value of light brown graph and leftmost value of dark brown graph?
Answer directly and concisely with only the answer, without any explanation. \quad (Ground truth: 0.32)
\qualsep
\textbf{BF16 Response:} 0.325 \qok\quad
\textit{Numerically inexact. The exact ratio is $16/50 = 0.32$.}
\qualsep
\textbf{KIVI Response:} To find the ratio of the least value of the light brown graph to the leftmost value of the dark brown graph, let's
analyze the data from the chart. 1. Identify the values: The light brown graph represents the percentage of registered voters who believe
``Things will be pretty much the same regardless of who is elected.'' \ldots{} 2. Find the values: The leftmost value of the dark brown graph
(the first data point) is \qcut~\qno
\qualsep
\textbf{DKVQ Response:} Of course, let's break down the information from the chart to find the ratio. 1. Identify the values on the
chart: \ldots{} 2. Find the values: The leftmost value of the dark brown graph is at the year 2000, which is 50\% \qcut~\qno
\qualsep
\textbf{OScaR Response:} To find the ratio of the least value of the light brown graph to the leftmost value of the dark brown graph, we
need to identify the values of the two lines on the graph. 1. Identify the light brown graph: \ldots{} The values for this line are:
2000: 44, 2004: 29, 2008: 32, 2012: 34, 20 \qcut~\qno
\qualsep
\textbf{AKVQ-VL Response:} Based on the line chart provided, we can determine the ratio of the least value of the light brown graph to the
leftmost value of the dark brown graph by following these steps: 1. Identify the values: \ldots{} 2. Identify the least value of the light
brown graph: The light brown graph has a value of 16\% at the year 20 \qcut~\qno\\
\errtype{Begins an explanation and gives no answer within the token limit}
\qualsep
\textbf{CATR (Ours) Response:} 0.32 \qok
\end{minipage}
\end{qualbox}
\caption{\textbf{Qualitative example on Qwen3-VL-2B, OCRBench.}
The official OCRBench scorer marks the BF16 response as correct because the reference string
\texttt{0.32} is a substring of \texttt{0.325}.
CATR returns the exact ratio directly, as requested.
All four quantized baselines start a step-by-step explanation and reach the 128-token limit before giving a ratio.}
\label{fig:supp-qual-2}
\end{figure*}

\begin{figure*}[t]
\small
\begin{qualbox}{Example 4. \textbf{Qwen3-VL-4B-Instruct}, AI2D (food web)}
\begin{minipage}[c]{0.26\linewidth}\centering
  \includegraphics[width=0.9\linewidth]{figures/qualitative/qual_4B_ai2d244.jpg}
\end{minipage}\hfill
\begin{minipage}[c]{0.72\linewidth}
\textbf{Question:} From the above food web diagram, which change will increase in rabbit number?
\quad A.~increase in snake \quad B.~increase in plants \quad C.~decrease in snakes \quad D.~decrease in plants
\qualsep
\textbf{BF16 Response:} B. increase in plants \qok
\qualsep
\textbf{KIVI / DKVQ / OScaR / AKVQ-VL Response:} C. decrease in snakes \qno\\
\errtype{Wrong option; in this food web, the snake preys on the mouse, not on the rabbit}
\qualsep
\textbf{CATR (Ours) Response:} B. increase in plants \qok
\end{minipage}
\end{qualbox}

\vspace{4pt}
\begin{qualbox}{Example 5. \textbf{InternVL3.5-4B}, OCRBench (chart question answering)}
\begin{minipage}[c]{0.40\linewidth}\centering
  \includegraphics[width=\linewidth]{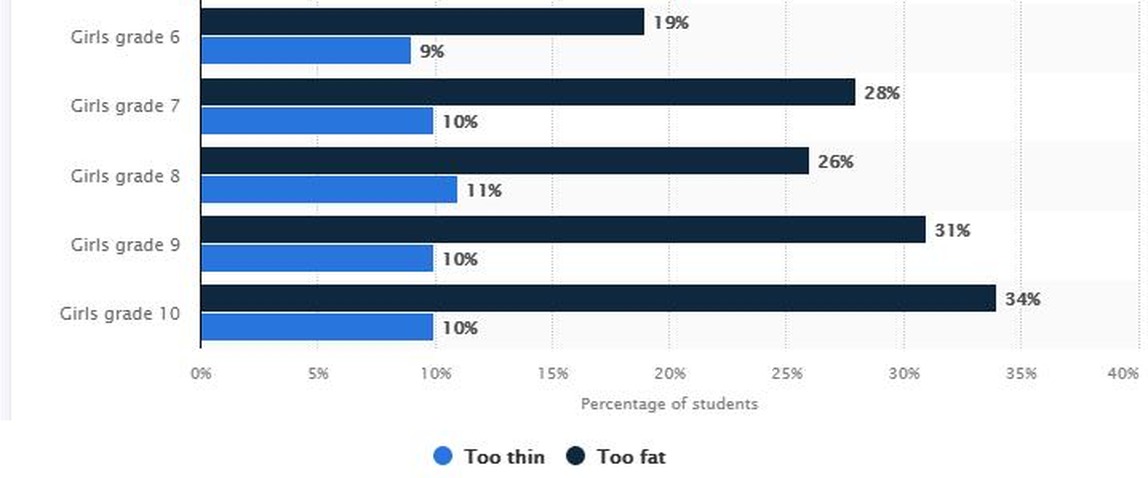}
\end{minipage}\hfill
\begin{minipage}[c]{0.57\linewidth}
\textbf{Question:} What's the average percentage of girls through grade 8 to 10 that report being fat? Answer directly and concisely with
only the answer, without any explanation. \quad (Ground truth: 30.33)
\qualsep
\textbf{BF16 / KIVI / DKVQ / OScaR / AKVQ-VL Response:} The average percentage of girls through grade 8 to 10 that report being fat is
28.33\%. \qno\\
\errtype{Wrong value; the bars for girls in grades 8, 9 and 10 read 26\%, 31\% and 34\%}
\qualsep
\textbf{CATR (Ours) Response:} The average percentage of girls through grade 8 to 10 that report being fat is
(26\% + 31\% + 34\%) / 3 = 30.33\%. \qok
\end{minipage}
\end{qualbox}
\caption{\textbf{Qualitative examples on Qwen3-VL-4B and InternVL3.5-4B.} Same protocol as Fig.~\ref{fig:supp-qual-1}.
In Example~5, the BF16 model also answers incorrectly and only CATR reads the three bars correctly. All examples in
Figs.~\ref{fig:supp-qual-1}--\ref{fig:supp-qual-3} are selected for illustration.}
\label{fig:supp-qual-3}
\end{figure*}

\end{document}